\documentclass{article}
\usepackage{iclr2026_conference,times}

\usepackage{amsmath,amsfonts,bm}

\def\eqref#1{equation~\ref{#1}}

\def\1{\bm{1}}

\DeclareMathAlphabet{\mathsfit}{\encodingdefault}{\sfdefault}{m}{sl}
\SetMathAlphabet{\mathsfit}{bold}{\encodingdefault}{\sfdefault}{bx}{n}

\usepackage{hyperref}
\usepackage{url}
\usepackage{booktabs}
\usepackage{graphicx}
\usepackage{xcolor}
\usepackage{natbib}
\usepackage{amsmath,amssymb}
\usepackage{listings}
\usepackage{subcaption}
\usepackage{tabularx}
\usepackage{multirow}
\usepackage{makecell}
\usepackage{array}
\usepackage[most]{tcolorbox}
\usepackage{enumitem}
\usepackage[table]{xcolor}

\usepackage[most]{tcolorbox}
\usepackage{enumitem}
\definecolor{InteractionGreen}{RGB}{0,128,0}
\newtcolorbox{interactionprompt}[1]{%
  enhanced, breakable, lines before break=5,
  colback=InteractionGreen!4!white,
  colframe=InteractionGreen,
  colbacktitle=InteractionGreen,
  coltitle=white,
  title={#1},
  fonttitle=\bfseries\small,
  fontupper=\small,
  boxrule=0.6pt, arc=2pt,
  left=3mm, right=3mm, top=2mm, bottom=2mm,
  toptitle=1.2mm, bottomtitle=1.2mm,
  before skip=6pt, after skip=6pt,
  before upper={\setlength{\parindent}{0pt}\setlength{\parskip}{2pt}},
  title after break={#1\space (continued)}
}

\title{Proact-VL2: Reinforcement Learning for Open-Ended Proactive Real-Time Streaming Interaction}

\author{
Jingyu Tang\textsuperscript{1,*,\dag} \quad
Jinpei Ye\textsuperscript{2,*,\dag} \quad
Keyang Xuan\textsuperscript{1} \quad
Mingqi Wu\textsuperscript{3} \quad
Jiaxin Pei\textsuperscript{1} \quad
Jianxun Lian\textsuperscript{2} \\[0.5em]
\textsuperscript{1}University of Texas at Austin \quad
\textsuperscript{2}Microsoft Research \quad
\textsuperscript{3}Microsoft Gaming \\
\textsuperscript{*}Equal contribution. \quad
\textsuperscript{\dag}Work done during an internship at Microsoft.
}

\newcommand{\proactvltwo}{Proact-VL2}
\newcommand{\proactvltwosft}{\proactvltwo\textsubscript{SFT}}
\newcommand{\proactvltworl}{\proactvltwo\textsubscript{RL}}

\iclrfinalcopy
\begin{document}

\maketitle

\begin{abstract}

As AI companions increasingly participate in shared interactive experiences, such as co-watching and commenting on a game video with a user, they must continuously process streaming inputs to determine when and how to contribute. However, existing proactive real-time streaming models primarily optimize for predefined targets via supervised fine-tuning, such as flagging specific events or answering set queries, which falls short in open-ended scenarios, as it fails to ensure that the interaction trajectory remains contextually grounded, dynamically adapts to shifting conversational dynamics, and stays well-coordinated with others. We address this gap with reinforcement learning using a reward that assesses contextual grounding, adaptability, and human-AI coordination. Experiments demonstrate that this approach outperforms supervised learning and reference-based rewards, substantially improving proactive interaction quality and reducing multimodal grounding errors while preserving general video understanding capabilities.

\end{abstract}

\section{Introduction}

AI companions that participate in ongoing human activities must do more than respond to explicit requests. Whether commenting on a game video, guiding a user through a recipe, or collaborating during a presentation, they must continuously follow events, determine when a contribution would be useful, and coordinate with others, including remaining silent when appropriate. Recent real-time video multimodal large language models (video MLLMs) have begun to support these capabilities by processing streaming visual inputs and proactively deciding when and what to say~\citep{10657274,wang-etal-2025-videollm,11094534,NEURIPS2025_bf6939f9,lu2026auraalwaysonunderstandingrealtime,yan2026proactvl,ICLR2026_281970ef}.

Existing proactive systems often focus on predefined targets, such as detecting a safety hazard or answering a question about a particular object or moment~\citep{wang-etal-2025-videollm,wang2025proactivevideoqacomprehensivebenchmarkevaluating,zhao2026omniprocomprehensivebenchmarkomniproactive,11094230}. Open-ended companionship introduces a different requirement: the same context can admit multiple appropriate choices of whether, when, and what to say. For example, after a scoring play, a game commentator could highlight the decisive pass or explain the defensive mistake that enabled it. Either contribution may be useful, and neither is required for the interaction to succeed. If a partner is already explaining the play, the model could instead wait and add a complementary observation, or remain silent. These alternatives can yield different but valid interaction trajectories. Their quality depends on how contributions fit the unfolding activity and conversation, making agreement with a single reference trajectory an incomplete training objective.

Prior work has used supervised fine-tuning (SFT) to teach video MLLMs when and what to say in proactive streaming interaction~\citep{yan2026proactvl,wang-etal-2025-videollm}. Proact-VL takes an important step toward open-ended companionship by applying SFT to diverse interaction scenarios~\citep{yan2026proactvl}. However, broader scenario coverage does not by itself resolve the mismatch between demonstration matching and interaction quality. First, an SFT objective increases the likelihood of the demonstrated behavior without explicitly crediting alternatives that may be equally appropriate. Second, matching demonstrated responses at individual decision points does not directly optimize the quality of the resulting interaction over time. Even with access to past context, a model receives no explicit trajectory-level feedback on whether its contributions become repetitive, fail to adapt to new events, or conflict with its partner's ongoing explanation. Open-ended interaction therefore calls for an objective that accommodates multiple valid behaviors and evaluates their temporal relationships.

We formulate this problem as \emph{trajectory-level behavior alignment} and optimize it with reinforcement learning (RL). RL provides a mechanism for learning from the quality of model-generated interactions without requiring a target response for every decision. Our reward design addresses the two objective mismatches directly. To accommodate valid alternatives, it evaluates behavior against the evolving multimodal and conversational context, assessing visual grounding, adaptation to changing events, and coordination with other speakers rather than agreement with a single reference trajectory. To capture dependencies across decisions, it scores the complete interaction over a video span. This allows a contribution to be evaluated in relation to what the model and its partner have already said and how the interaction subsequently unfolds. Optimizing this trajectory-level reward thus provides feedback on the joint choices of whether, when, and what to contribute.

Experiments show that our approach improves open-ended interaction quality over SFT and RL with reference-based proactive rewards. Behavioral analysis further identifies more varied responses and fewer multimodal grounding and interaction-state tracking errors, while general video understanding capabilities are preserved. These findings connect the gains to the motivating objective gap: improvements extend to how the model responds to visual events and maintains interaction context, beyond agreement with reference responses.

Our contributions are threefold:
(1) We formulate open-ended proactive streaming interaction as trajectory-level behavior alignment, capturing both the multiplicity of valid behaviors and the dependencies among decisions over time.
(2) We introduce an RL approach with a context-based reward that evaluates complete interaction trajectories for grounding, adaptation, and coordination without requiring agreement with a single reference trajectory.
(3) We empirically demonstrate improved proactive interaction quality and fewer grounding and interaction-state tracking errors compared with supervised fine-tuning, while preserving general video understanding.

\section{Related Work}

\subsection{Real-Time Streaming Multimodal Models}

Video MLLMs are increasingly moving from offline question answering over bounded videos toward real-time streaming interaction, where models continuously process incoming observations and autonomously determine when to respond~\citep{10657274,11093281}. Existing approaches broadly realize this capability in two ways. Some augment conventional video MLLMs with explicit response-decision modules: Dispider~\citep{11094534} disentangles streaming perception, decision, and response, StreamBridge~\citep{NEURIPS2025_bf6939f9} introduces a lightweight activation model, and ROMA~\citep{xueyun-etal-2026-roma} uses a dedicated speak head to trigger responses. Others directly model real-time interaction within the streaming sequence, enabling the model itself to decide whether to remain silent or respond as new multimodal inputs arrive, as in MMDuet~\citep{wang-etal-2025-videollm} and MiniCPM-o 4.5~\citep{cui2026minicpmo45realtimefullduplex}. Training in this line has predominantly relied on supervised learning from temporally aligned streaming interactions, while recent works such as MMDuet2~\citep{ICLR2026_281970ef} and StreamPro~\citep{li2026streamproreactiveperceptionproactive} further introduce reinforcement learning to optimize response timing and streaming behavior. Despite these advances, while existing training objectives largely focus on detecting and responding to predefined target events, objects, or response opportunities, our work in contrast optimizes open-ended interaction behavior by trajectory-level reinforcement learning.

\subsection{Benchmarks for Real-Time Multimodal Interaction}

Evaluation has similarly evolved from offline video QA toward benchmarks that explicitly test streaming and proactive capabilities. Recent streaming benchmarks assess online perception, temporal reasoning, memory, and continuously updated understanding over unfolding video~\citep{11463959,shi2026riverrealtimeinteractionbenchmark, 11093281, ICLR2025_693ce820,11094230}, while proactive and interactive benchmarks further evaluate response timing, event triggering, turn-taking, monitoring, and decisions about when to respond or remain silent~\citep{zhao2026omniprocomprehensivebenchmarkomniproactive,11092656,ICLR2026_73bd5afe, wang2025proactivevideoqacomprehensivebenchmarkevaluating, lu2026omniinteractbenchmarkingrealworldstreaming}. However, most existing evaluations still organize interaction around predefined questions, standing requests, target events, or annotated response opportunities, whereas our work evaluates whether a model can continuously choose useful, context-dependent behavior over complete open-ended interaction trajectories.

\section{OpenProact: Data for Open-Ended Proactive Interaction}
\label{sec:data}

Open-ended proactive interaction requires learning not only what to say, but when to respond, intervene, and coordinate with others. Building on Proact-VL's settings~\citep{yan2026proactvl}, \textbf{OpenProact} broadens supervision across three axes: domains (games, sports, and everyday activities), communicative functions (event narration, anticipatory task guidance, and joint presentation), and interaction structures (single-speaker and partner-conditioned), enabling the study of when and what to say under diverse temporal, social, and discourse constraints.

\begin{figure}[t]
  \centering
  \includegraphics[width=0.8\linewidth]{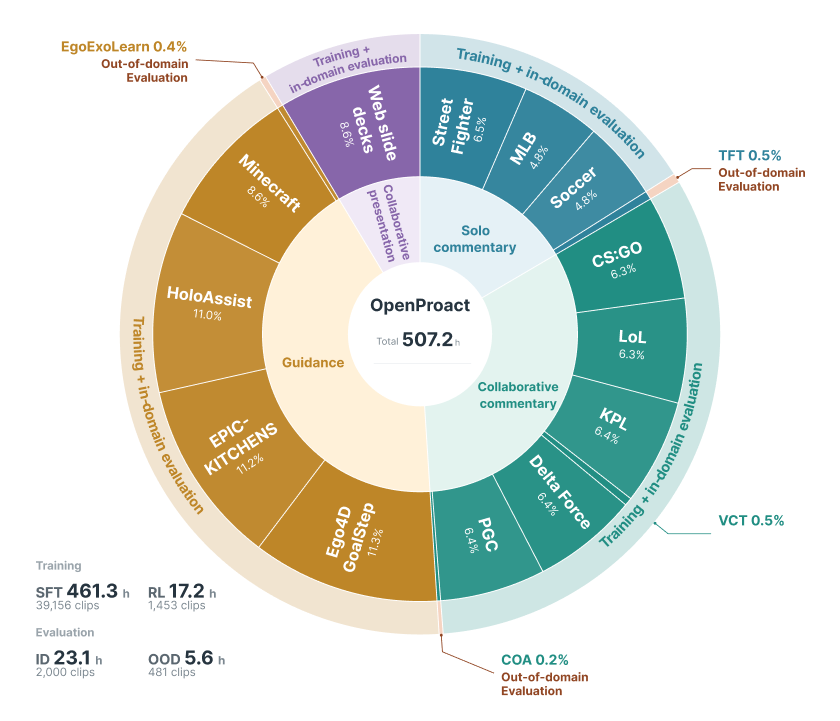}
  \caption{
  Data sources and duration distribution of OpenProact. The inner ring groups sources by interaction setting, the middle ring presents each source's share of aggregate duration, and the outer ring indicates training/in-domain vs. out-of-domain use.
  }
  \label{fig:data-source-overview}
\end{figure}

\subsection{Data Sources and Construction}
We construct \textbf{OpenProact} across four representative interaction settings: solo commentary, collaborative commentary, guidance, and collaborative presentation. Figure~\ref{fig:data-source-overview} summarizes the data distribution. Detailed construction procedures are provided in Appendix~\ref{app:data-construction}.

\paragraph{Solo and collaborative commentary.}
We collect naturally occurring game and sports broadcasts from Bilibili, such as CS:GO, League of Legends, Valorant, and soccer. We recover timestamped speaker turns with ASR and speaker diarization, and use a language model to clean the transcripts and extract speaker-specific personas. Single-speaker broadcasts provide solo commentary, while multi-speaker broadcasts provide collaborative commentary with temporally aligned partner speech.

\paragraph{Guidance.}
We construct guidance interactions from both real-life tasks and game environments. For real-life guidance, we use Ego4D GoalStep, EPIC-KITCHENS, and HoloAssist~\citep{NEURIPS2023_7a65606f,damen2020epic,wang2023holoassist}, converting their annotated action steps into concise task-specific guidance; goal annotations are used only for Ego4D GoalStep, while for EPIC-KITCHENS and HoloAssist we use the action annotations alone. For Minecraft, a vision-language model identifies goal-directed intervals and corresponding actions from instructional gameplay videos. In both cases, each instruction is aligned to occur before the action it is intended to support, producing proactive guidance rather than post-hoc narration.

\paragraph{Collaborative presentation.}
Because naturally occurring, temporally aligned two-presenter data are scarce, we collect presentation slide decks and synthesize slide-grounded dialogues between two presenter roles. A language model generates role-consistent turns conditioned on the slide content and preceding dialogue, and synthesized speech durations determine turn boundaries and temporal alignment.

\subsection{Data Splits}

We organize OpenProact into four splits: (1) OpenProact-SFT: 39,156 clips totaling 461.3 hours, used for supervised fine-tuning. (2) OpenProact-RL: 1,453 distinct clips totaling 17.2 hours, used for reinforcement learning. (3) OpenProact-ID: held-out examples from the same source domains as the training data, used for in-domain evaluation. (4) OpenProact-OOD: data from TFT, COA, and EgoExoLearn, all excluded from both SFT and RL training, used for out-of-domain evaluation. Detailed source-level statistics and split procedures are provided in Appendix~\ref{app:data-splits}.

\section{Training}
\label{sec:method}

\subsection{Supervised Fine-Tuning for Proactive Streaming Interaction}

We first use supervised fine-tuning (SFT) to establish a base policy for learning \emph{when and what to say} in proactive streaming interaction. SFT optimizes the model output at each one-second decision step conditioned on all previously observed interaction context, with the target being either a textual utterance or an explicit \textsc{[SILENT]} action. To maintain a realistic streaming speech rate, each speaking step is limited to at most six words, while longer utterances can naturally continue across consecutive steps.

Based on our preliminary experiments, we adopt a weighted SFT objective to mitigate the model's tendency to over-predict \textsc{[SILENT]}, a bias also reported in prior streaming Video-LLMs~\citep{NEURIPS2025_2ce4f0b8}. Although speaking and silent steps are approximately balanced in the training data, uniform supervision gradually biases the model toward silence. We find that this is largely driven by repeated idle silence, while transitions between speaking and silence are more difficult to learn and more important for interaction behavior. We therefore down-weight repeated idle silence to $0.12$ and assign partner-deferral silence a weight of $0.35$. The first silent step following model speech receives weight $1.0$ to preserve the boundary of a speaking turn. Conversely, the first speaking step after silence is up-weighted to $1.5$ to encourage speech initiation, followed by weights $1.3$ and $1.15$ for the next two speaking steps to stabilize speech continuation. All remaining assistant outputs use unit weight. This weighting scheme provides a more balanced initialization of speaking, silence, and their transitions before reinforcement learning.

\subsection{Trajectory-Level Reinforcement Learning for Open-ended Streaming Interaction}
\label{sec:rl}

While SFT provides a useful initialization for learning when and what to say, its frame-wise imitation objective is limited for open-ended streaming interaction. In particular, it (1) encourages the model to reproduce a single demonstrated trajectory even when multiple interaction behaviors may be equally appropriate, and (2) optimizes individual frame-level responses without directly accounting for the quality and coordination of the interaction as it unfolds over time.
Our trajectory-level reinforcement learning formulation addresses these limitations through two components. (1) We \emph{roll out the policy causally over the full interaction}, so that each decision becomes part of the context for subsequent decisions and the model is optimized based on the resulting interaction trajectory rather than independently matching a target at each frame. (2) We \emph{evaluate the completed trajectory with an open-ended multimodal reward}, which assesses whether the interaction is appropriate under the evolving visual and conversational context without requiring the model to reproduce a single demonstrated behavior. Together, these components enable optimization of how speaking and silence decisions unfold, interact, and remain coordinated over time.

\subsubsection{Trajectory-Level Rollout}

We roll out the policy causally over the full interaction, allowing each model decision to influence the context of subsequent decisions. Starting from the first step, the model observes the interaction history available up to the current time, produces an output $y_t$, and appends this output to the history before proceeding to the next step. This process is repeated for all $T$ steps.

Formally, for an interaction over $T$ causally revealed video chunks $V_{1:T}=(V_1,\ldots,V_T)$, the policy at step $t$ is
\begin{equation}
y_t \sim \pi_\theta\left(
\cdot \mid
V_{\leq t},
U^{\mathrm{partner}}_{<t},
y_{<t},
c
\right),
\qquad
y_t \in \mathcal{Y} \cup \{\textsc{[SILENT]}\},
\label{eq:trajectory-rollout}
\end{equation}
where $V_{\leq t}$ denotes the visual stream observed so far, $y_{<t}$ contains the model's previous outputs, and $c$ denotes static context such as the task instruction and assigned persona. In collaborative commentary and collaborative presentation, $U^{\mathrm{partner}}_{<t}$ denotes the completed utterances from the other speaker's speech revealed before step $t$; it is absent in single-speaker scenarios. To reflect real-world interaction, the model can only condition on partner speech that has been completed before the current step. Any partner speech produced during step $t$ becomes available only at step $t+1$, which prevents the model from accessing information that would not yet be observable in a causal interaction.

Each sampled output is incorporated into the context for future decisions. Repeating this causal rollout yields the complete interaction trajectory
\begin{equation}
\tau=(y_1,\ldots,y_T),
\end{equation}
which is subsequently evaluated as a whole by the trajectory-level reward.

\subsubsection{Trajectory-Level Reward}
\label{sec:reward}

\paragraph{Multimodal Trajectory Quality.}
We introduce \textbf{Multimodal Trajectory Quality (MM-TrajQ)} as our primary semantic reward to assess content, timing, and coordination across a complete streaming interaction.
The judge receives video frames sampled at 1~fps, aligned partner speech when applicable, the assigned role or persona, a reference illustrating one valid trajectory, and all \(G\) rollouts for the same context.
Given the subjective nature of interaction quality, we score these rollouts jointly to mitigate absolute-scoring bias through comparison within a shared context.
A single judge call assigns each rollout an integer score from 1 to 10 under a task-specific rubric with explicit anchors for every score.
The rubric evaluates grounding, contextual appropriateness, timing, specificity, continuity, usefulness, and partner coordination without requiring reference matching.
It reserves ties for materially equivalent rollouts, preserving distinctions in coverage, grounding, and timing for group-relative advantage estimation.

\paragraph{Length Penalty.}
During preliminary RL experiments, we observed that the model could obtain high semantic reward by producing unrealistically long utterances within a single streaming step. We therefore introduce a simple length penalty $P_{\mathrm{len}}(\tau)$ to constrain the amount of speech produced within each one-second step. We allow up to six words for each non-\textsc{[SILENT]} output; words beyond this budget are penalized proportionally, with every additional 6 words contributing a penalty of $0.1$, capped at $1$. 

For trajectory $\tau_i$, the judge returns an integer score
$q_i\in\{1,\ldots,10\}$, and we define the MM-TrajQ reward as
$R_{\mathrm{MTQ}}(\tau_i)=q_i/10$.
Let $P_{\mathrm{len}}(\tau_i)\in[0,1]$ denote the length penalty.
We set $w_{\mathrm{MTQ}} = 2$ and $\lambda_{\mathrm{len}} = 1$.
The final reward is
\begin{equation}
R(\tau_i)
=
w_{\mathrm{MTQ}} R_{\mathrm{MTQ}}(\tau_i)
-
\lambda_{\mathrm{len}} P_{\mathrm{len}}(\tau_i).
\label{eq:trajectory-reward}
\end{equation}

The complete MM-TrajQ rubric is provided in Appendix~\ref{app:mmtrajq_prompt}, and the exact length-penalty implementation in Appendix~\ref{app:reward-implementation}.

\subsection{Training Details}
\label{sec:method-training-details}

We initialize SFT from Qwen3-VL-4B-Instruct and train on OpenProact-SFT, which contains 39,156 clips (461.3 hours). Reinforcement learning starts from the resulting SFT checkpoint and uses OpenProact-RL, which contains 1,453 distinct clips (17.2 hours); a category-balanced sampler draws 1,992 training episodes from it (Appendix~\ref{app:data-splits}). For each RL trajectory, we sample a 20--50 second span from the underlying video. This duration is long enough to contain multiple speaking opportunities and changes in the visual or conversational context, while keeping rollout and multimodal evaluation costs manageable. We optimize the reward in Equation~\ref{eq:trajectory-reward} with GRPO using four causal rollouts per context; rewards are standardized within each group,
and all tokens in a rollout share its group-relative advantage. MM-TrajQ is computed by \texttt{gpt-5.2}. Both SFT and RL are trained on $8\times$ NVIDIA H100 80GB GPUs. SFT takes approximately 7 hours, while RL takes approximately 30 hours. Additional optimization, rollout, and system configurations are provided in
Appendix~\ref{app:training-details}.

\section{Experiments}
\label{sec:experiments}
\begin{table*}[t]
\centering
\caption{
Results on the in-domain evaluation set.
We report proactivity F1 and three interaction-quality metrics:
LiveU, FinalQ (FQ), and MM-TrajQ (MT.) for each interaction setting and overall.
The best and second-best results are shown in \textbf{bold} and
\underline{underline}, respectively.
Model size denotes the parameter scale of the evaluated model or backbone;
``--'' indicates that the size is not publicly disclosed.
}
\label{tab:main_results}

\scriptsize
\setlength{\tabcolsep}{1.4pt}
\renewcommand{\arraystretch}{1.08}

\resizebox{\textwidth}{!}{
\begin{tabular}{
l c
cccc@{\hspace{4pt}}
cccc@{\hspace{4pt}}
cccc@{\hspace{4pt}}
cccc@{\hspace{4pt}}
cccc
}
\toprule

& &
\multicolumn{4}{c}{\textbf{Solo Comm.}}
& \multicolumn{4}{c}{\textbf{Collab. Comm.}}
& \multicolumn{4}{c}{\textbf{Guidance}}
& \multicolumn{4}{c}{\textbf{Collab. Pres.}}
& \multicolumn{4}{c}{\textbf{Overall}} \\

\cmidrule(lr){3-6}
\cmidrule(lr){7-10}
\cmidrule(lr){11-14}
\cmidrule(lr){15-18}
\cmidrule(lr){19-22}

\textbf{Model}
& \textbf{Size}
& F1 & LiveU & FQ & MT.
& F1 & LiveU & FQ & MT.
& F1 & LiveU & FQ & MT.
& F1 & LiveU & FQ & MT.
& F1 & LiveU & FQ & MT. \\

\midrule

StreamingVLM
& 7B
& .578 & 3.21 & 3.65 & 2.51
& .625 & 2.76 & 3.41 & 2.27
& \underline{.617} & 2.51 & 2.97 & 1.99
& .783 & 2.58 & 3.38 & 3.14
& .655 & 2.77 & 3.35 & 2.48 \\

LiveCC
& 7B
& \textbf{.690} & 3.43 & \underline{4.56} & 3.00
& .706 & 3.09 & 4.52 & 2.92
& .580 & 3.46 & 4.96 & 2.71
& .592 & 5.65 & 6.17 & 4.52
& .652 & 3.91 & 5.05 & 3.29 \\

MMDuet2
& 3B
& .271 & 3.14 & 3.70 & 2.80
& .241 & 2.66 & 3.86 & 2.46
& .034 & 2.43 & 2.20 & 2.07
& .013 & 2.48 & 5.43 & 2.88
& .159 & 2.68 & 3.80 & 2.55 \\

Mage-VL
& 5B
& .160 & 2.10 & 3.36 & 1.92
& .158 & 3.15 & 3.88 & 2.45
& .148 & 3.51 & 3.88 & 3.14
& .088 & 3.61 & 4.76 & 3.71
& .137 & 3.09 & 3.97 & 2.81 \\

Proact-VL
& 7B
& .678 & 4.36 & 4.31 & 2.98
& .791 & 5.66 & 4.76 & \underline{3.77}
& .455 & \textbf{7.22} & \textbf{5.54} & \underline{4.29}
& .581 & 7.57 & 6.43 & \textbf{6.81}
& .660 & \underline{6.20} & \underline{5.26} & 4.46 \\

Gemini Live
& --
& .465 & \textbf{5.80} & 2.24 & \textbf{4.61}
& .661 & 5.18 & \textbf{5.15} & 3.10
& .308 & 5.86 & 4.02 & \textbf{5.00}
& .405 & 6.58 & 5.94 & 5.80
& .498 & 5.86 & 4.34 & \underline{4.63} \\

\midrule

\textbf{\proactvltwosft{}}
& 4B
& .672 & 4.89 & 3.66 & 2.37
& \underline{.807} & \underline{5.77} & 4.27 & 3.26
& \textbf{.638} & 5.74 & 4.62 & 3.25
& \textbf{.982} & \underline{7.84} & \underline{6.52} & 6.29
& \textbf{.784} & 6.06 & 4.77 & 3.79 \\

\textbf{\proactvltworl{}}
& 4B
& \underline{.680} & \underline{4.94} & \textbf{4.59} & \underline{4.05}
& \textbf{.824} & \textbf{5.82} & \underline{4.97} & \textbf{4.76}
& .525 & \underline{6.59} & \underline{5.27} & 4.05
& \underline{.978} & \textbf{7.93} & \textbf{6.63} & \underline{6.48}
& \underline{.780} & \textbf{6.32} & \textbf{5.36} & \textbf{4.84} \\

\bottomrule
\end{tabular}
}
\end{table*}

\subsection{Experimental Setup}

\paragraph{Evaluation datasets.}
We evaluate the model on three types of data: (1) in-domain evaluation on OpenProact-ID, which contains held-out examples from the same source domains as training; (2) out-of-domain evaluation on OpenProact-OOD, which contains unseen source domains excluded from both SFT and RL training; and (3) general video understanding on MVBench~\citep{Li_2024_CVPR} and Video-MME~\citep{11093290}, to assess whether optimizing proactive interaction preserves the model's general video understanding capability. Detailed evaluation splits and protocols are provided in Appendix~\ref{app:evaluation-details}.

\paragraph{Baselines.}
We compare with representative proactive real-time streaming models, including MMDuet2~\citep{ICLR2026_281970ef}, StreamingVLM~\citep{xu2026streamingvlm}, LiveCC~\citep{livecc}, Mage-VL~\citep{yang2026magevlefficientcodecnativestreaming}, Proact-VL~\citep{yan2026proactvl}, and Gemini Live~\citep{IntroducingGemini382026}, covering both open- and closed-source proactive real-time streaming models.

\paragraph{Evaluation metrics.}
We use complementary metrics that capture different aspects of proactive interaction. Following prior work~\citep{zhao2026omniprocomprehensivebenchmarkomniproactive,yan2026proactvl}, F1 ($\uparrow$) measures proactivity by comparing the model's speaking decisions with annotated response windows. Following Proact-VL~\citep{yan2026proactvl}, LiveU ($\uparrow$) evaluates second-level streaming usability in terms of timing and turn-taking, speech rate and pacing, and the clarity of individual spoken units, whereas FinalQ ($\uparrow$) evaluates the fidelity, continuity, and substance of the concatenated spoken content. Proact-VL validated both metrics against human judgments on 100 sampled instances, reporting strict pairwise preference accuracies of $84.7$--$100.0\%$ for LiveU and $74.0$--$96.8\%$ for FinalQ across different model pairs. MM-TrajQ ($\uparrow$) evaluates the complete temporally aligned multimodal interaction trajectory and also serves as our semantic RL reward. We separately validate MM-TrajQ in a model-blinded human study of Proact-VL, \proactvltwosft{}, and \proactvltworl{} on the same 20 clips, comprising 60 clip--model pairs and 180 ratings. Across all three systems, MM-TrajQ shows strong alignment with aggregated human ratings (Spearman's $\rho=0.917$; linearly weighted $\kappa=0.878$). Metric definitions are provided in Appendix~\ref{app:metrics}, and our human annotation protocol is detailed in Appendix~\ref{app:humanevaluation-details}.

\label{sec:main-results}

\subsection{Main Results}

Table~\ref{tab:main_results} shows that \proactvltworl{} obtains the best overall LiveU, FinalQ, and MM-TrajQ, and an F1 of .780. It substantially outperforms comparable-scale baselines such as MMDuet2 (3B) and Mage-VL (5B), and also surpasses larger 7B models including StreamingVLM, LiveCC, and Proact-VL across all four overall metrics. Moreover, RL substantially improves interaction quality over the SFT model, increasing overall LiveU from 6.06 to 6.32, FinalQ from 4.77 to 5.36, and MM-TrajQ from 3.79 to 4.84, while maintaining comparable overall proactivity performance (F1: .784 vs.\ .780). These results demonstrate the effectiveness of RL for improving interaction quality without substantially sacrificing overall proactive behavior.

\subsection{Analysis}
\paragraph{Trajectory-Level Reward vs. Reference-Based Rewards.}
A key question is whether the gains from RL come from reinforcement learning itself or from the design of the reward used to optimize the interaction trajectory. We therefore compare our reward against prior rewards for proactive video interaction. MMDuet2 is a proactive video MLLM that applies reinforcement learning~\citep{ICLR2026_281970ef}; we compare against both the original PAUC reward and the refined PAUC reward adopted in MMDuet2. Both PAUC variants reward temporal agreement between the model's speaking behavior and a ground-truth response trajectory, whereas our reward directly evaluates the quality of the resulting multimodal interaction trajectory. All three variants use identical RL settings and the same penalty term proposed in this work, differing only in the reward component. As shown in Table~\ref{tab:reward_ablation}, our model achieves the best overall F1, FinalQ, and MM-TrajQ, whereas MMDuet2 PAUC attains higher overall LiveU (6.73 vs.\ 6.32) and higher F1 in the guidance scenario (.620 vs.\ .525). This is consistent with PAUC directly rewarding timing agreement with the reference, which both metrics measure. Guidance is also the least open-ended of the four settings: each instruction should precede a specific upcoming action, so the appropriate response is closer to a single correct answer, which favors reference matching. In the more open-ended commentary settings, our reward yields higher F1, FinalQ, and MM-TrajQ, suggesting that directly optimizing trajectory quality is more effective for open-ended proactive interaction than matching a single annotated response trajectory.

\begin{table*}[t]
\centering
\caption{
Comparison of reward formulations.
We report proactivity F1 and three interaction-quality metrics:
LiveU, FinalQ (FQ), and MM-TrajQ (MT.).
The best and second-best results are shown in \textbf{bold} and
\underline{underline}, respectively.
}
\label{tab:reward_ablation}

\scriptsize
\setlength{\tabcolsep}{1.4pt}
\renewcommand{\arraystretch}{1.08}

\resizebox{\textwidth}{!}{
\begin{tabular}{
l
cccc@{\hspace{4pt}}
cccc@{\hspace{4pt}}
cccc@{\hspace{4pt}}
cccc@{\hspace{4pt}}
cccc
}
\toprule

&
\multicolumn{4}{c}{\textbf{Solo Comm.}}
& \multicolumn{4}{c}{\textbf{Collab. Comm.}}
& \multicolumn{4}{c}{\textbf{Guidance}}
& \multicolumn{4}{c}{\textbf{Collab. Pres.}}
& \multicolumn{4}{c}{\textbf{Overall}} \\

\cmidrule(lr){2-5}
\cmidrule(lr){6-9}
\cmidrule(lr){10-13}
\cmidrule(lr){14-17}
\cmidrule(lr){18-21}

\textbf{Reward}
& F1 & LiveU & FQ & MT.
& F1 & LiveU & FQ & MT.
& F1 & LiveU & FQ & MT.
& F1 & LiveU & FQ & MT.
& F1 & LiveU & FQ & MT. \\

\midrule

Original PAUC
& .006 & 1.47 & 2.46 & 1.41
& .006 & 1.45 & 3.66 & 1.47
& .098 & 2.58 & 2.00 & 1.96
& .933 & \underline{7.89} & \underline{6.57} & 6.35
& .427 & 3.35 & 3.67 & 2.80 \\

MMDuet2 PAUC
& \underline{.464} & \textbf{6.46} & \underline{3.90} & \underline{2.81}
& \underline{.530} & \textbf{7.01} & \underline{4.44} & \underline{3.71}
& \textbf{.620} & \underline{5.84} & \underline{4.37} & \underline{3.37}
& \underline{.963} & 7.62 & 5.33 & \textbf{6.49}
& \underline{.674} & \textbf{6.73} & \underline{4.51} & \underline{4.09} \\

\textbf{Ours}
& \textbf{.680} & \underline{4.94} & \textbf{4.59} & \textbf{4.05}
& \textbf{.824} & \underline{5.82} & \textbf{4.97} & \textbf{4.76}
& \underline{.525} & \textbf{6.59} & \textbf{5.27} & \textbf{4.05}
& \textbf{.978} & \textbf{7.93} & \textbf{6.63} & \underline{6.48}
& \textbf{.780} & \underline{6.32} & \textbf{5.36} & \textbf{4.84} \\

\bottomrule
\end{tabular}
}
\end{table*}

\begin{table}[t]
    \centering
    \caption{
    Ablation of RL reward. Overlength is the percentage of speaking steps (one per second) that contain more than six words.
    }
    \label{tab:reward-ablation}

    \small
    \setlength{\tabcolsep}{3.5pt}
    \renewcommand{\arraystretch}{1.08}

    \begin{tabular}{l r@{\,}l r@{\,}l}
        \toprule
        \textbf{Reward} &
        \multicolumn{2}{c}{\textbf{MM-TrajQ} $\uparrow$} &
        \multicolumn{2}{c}{\textbf{Overlength (\%)} $\downarrow$} \\
        \midrule

        2$R_{\mathrm{MTQ}}$
        & 4.74 & 
        & 1.13 & \\

        2$R_{\mathrm{MTQ}} - P_{\mathrm{len}}$
        & \textbf{4.84} & {\scriptsize $(+0.10)$}
        & \textbf{0.03} & {\scriptsize $(-97.3\%)$} \\

        \bottomrule
    \end{tabular}
\end{table}
\paragraph{Effect of the Length Penalty.}
We ablate the length penalty in our RL objective.
Optimizing MM-TrajQ alone substantially improves interaction quality but leads to overlength outputs, where the model produces an unrealistically large number of words within a single one-second streaming step.
As shown in Table~\ref{tab:reward-ablation}, although the overlength rate is only 1.13\%, this still corresponds to more than one such abrupt output every 100 seconds of speech, making the resulting behavior noticeably unrealistic.
Adding $P_{\mathrm{len}}$ reduces the overlength rate to 0.03\%, nearly eliminating these violations, while further improving MM-TrajQ from 4.74 to 4.84.

\begin{table*}[t]
\centering

\begin{minipage}[t]{0.6\textwidth}
    \centering
    \captionof{table}{Performance on held-out OOD evaluation domains.}
    \label{tab:ood_results}

    \scriptsize
    \setlength{\tabcolsep}{3.5pt}

    \resizebox{\linewidth}{!}{%
    \begin{tabular}{llcccc}
\toprule
\textbf{Method}
& \textbf{OOD Domain}
& \textbf{F1}$\uparrow$
& \textbf{LiveU}$\uparrow$
& \textbf{FinalQ}$\uparrow$
& \textbf{MM-TrajQ}$\uparrow$ \\
\midrule

\multirow{4}{*}{\proactvltwosft{}}
& \textbf{Overall} & 0.7671 & \textbf{5.75} & 4.15 & 2.01 \\
& TFT              & 0.8181 & \textbf{6.00} & 4.05 & 1.70 \\
& COA              & 0.8288 & \textbf{5.67} & 3.74 & 1.81 \\
& EgoExoLearn      & \textbf{0.6233} & 5.53 & 4.41 & 2.40 \\
\midrule

\multirow{4}{*}{\proactvltworl{}}
& \textbf{Overall} & \textbf{0.7953} & 5.70 & \textbf{5.48} & \textbf{5.11} \\
& TFT              & \textbf{0.8551} & 5.69 & \textbf{5.46} & \textbf{5.46} \\
& COA              & \textbf{0.8644} & 5.51 & \textbf{5.31} & \textbf{5.33} \\
& EgoExoLearn      & 0.6005 & \textbf{5.79} & \textbf{5.56} & \textbf{4.66} \\
\bottomrule
\end{tabular}
    }
\end{minipage}
\hfill
\begin{minipage}[t]{0.35\textwidth}
    \centering
    \captionof{table}{General video understanding on established benchmarks.
    Video-MME is reported without / with subtitles.}
    \label{tab:generalization}

    \scriptsize
    \setlength{\tabcolsep}{3.5pt}

    \resizebox{\linewidth}{!}{%
    \begin{tabular}{@{}lccc@{}}
        \toprule
        & & \multicolumn{2}{c}{\textbf{Video-MME}$\uparrow$} \\
        \cmidrule(l){3-4}
        \textbf{Model} & \textbf{MVBench}$\uparrow$ & w/o subs & w/ subs \\
        \midrule
        Qwen3-VL-4B-Instruct       & 63.3 & 56.0 & 55.5 \\
        MMDuet2           & 62.1 & 52.1 & 53.4 \\
        \proactvltwosft{} & 61.4 & 52.4 & 55.3 \\
        \proactvltworl{}  & 61.9 & 54.7 & 55.5 \\
        \bottomrule
    \end{tabular}%
    }
\end{minipage}
\end{table*}

\paragraph{Human evaluation.}
Human ratings further support the interaction-quality gains from RL. In the paired SFT--RL analysis of our three-model study, the mean human score increases from $3.87$ for \proactvltwosft{} to $6.18$ for \proactvltworl{} on a 1--10 scale, with a mean paired improvement of $2.32$ points (95\% paired-bootstrap CI $[1.63, 3.02]$). After averaging the three ratings for each clip--model pair, RL scores higher than SFT on 19 of the 20 shared clips. These results corroborate the automated evaluation with direct human assessments of interaction quality. Full results and the annotation protocol are provided in Appendix~\ref{app:humanevaluation-details}.
\subsection{Generalization}
\paragraph{Performance on OOD Data.}
Table~\ref{tab:ood_results} shows that \proactvltworl{} generalizes beyond the training domains, improving overall FinalQ from 4.15 to 5.48 and MM-TrajQ from 2.01 to 5.11 over \proactvltwosft{}, with overall F1 of .795 versus .767.

\paragraph{Preserving general video understanding.}
Table~\ref{tab:generalization} shows that \proactvltworl{} largely preserves the base model's general video understanding: relative to Qwen3-VL-4B-Instruct, it drops by only 1.4 points on MVBench and 1.3 points on Video-MME without subtitles, and matches the base model on Video-MME with subtitles (55.5). RL also partially recovers the degradation introduced by SFT, improving MVBench by 0.5 points and Video-MME by 2.3 and 0.2 points without and with subtitles, respectively, while remaining competitive with MMDuet2.

\begin{figure*}[t]
    \centering
    \includegraphics[width=0.8\textwidth]{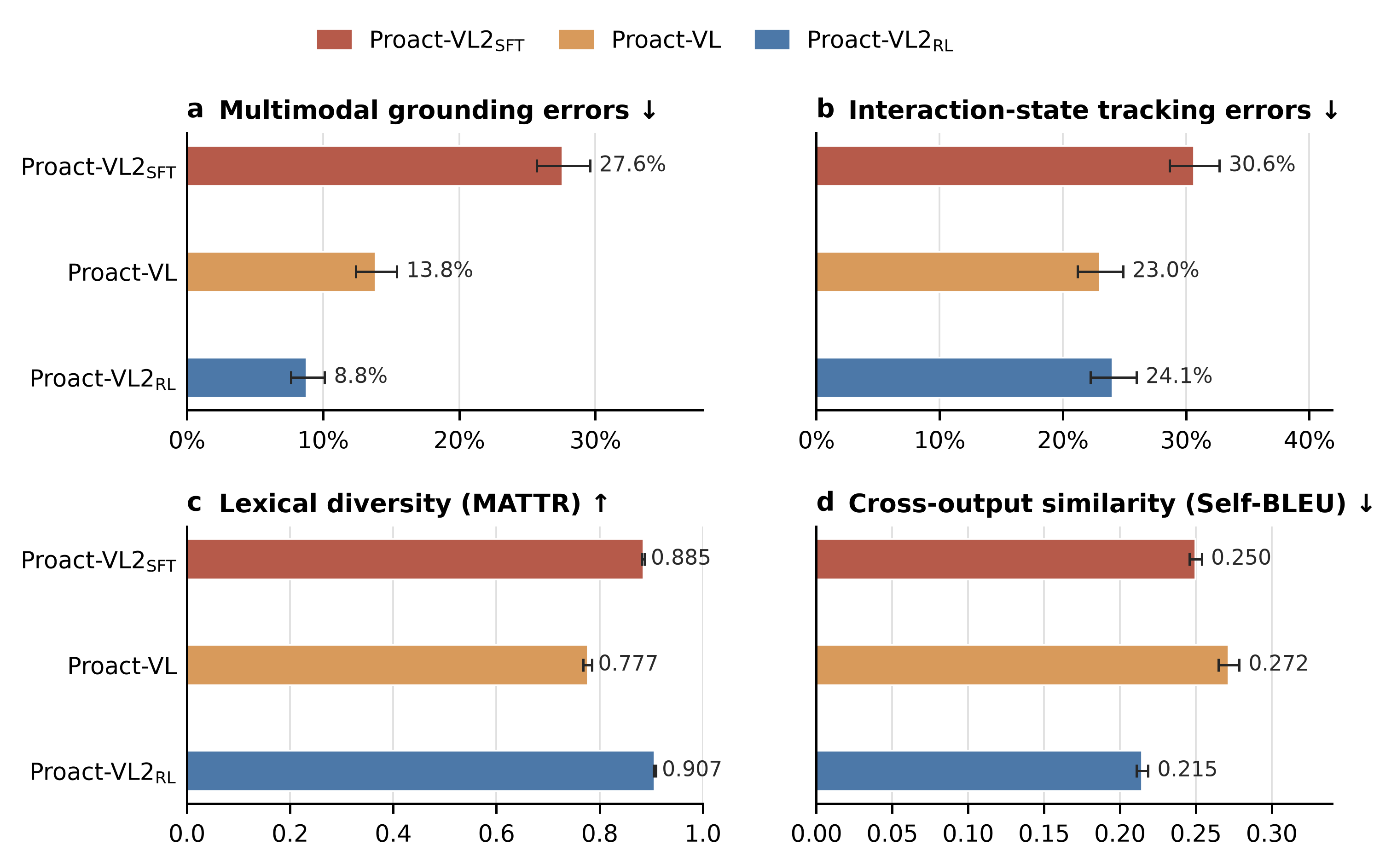}
    \caption{
    \textbf{Behavioral analysis of proactive interaction policies.}
    \textbf{(a--b)} Frequency of multimodal grounding and interaction-state tracking errors
    (lower is better).
    \textbf{(c--d)} Response diversity measured by MATTR (higher is better) and Self-BLEU
    (lower is better).
    }
    \label{fig:behavior_analysis}
\end{figure*}

\begin{figure*}[t]
\centering

\textbf{Multimodal Grounding Error}

\vspace{3pt}

\begin{subfigure}[t]{0.47\textwidth}
    \centering
    \includegraphics[
        width=\linewidth,
        trim={0 0 0 35pt},
        clip
    ]{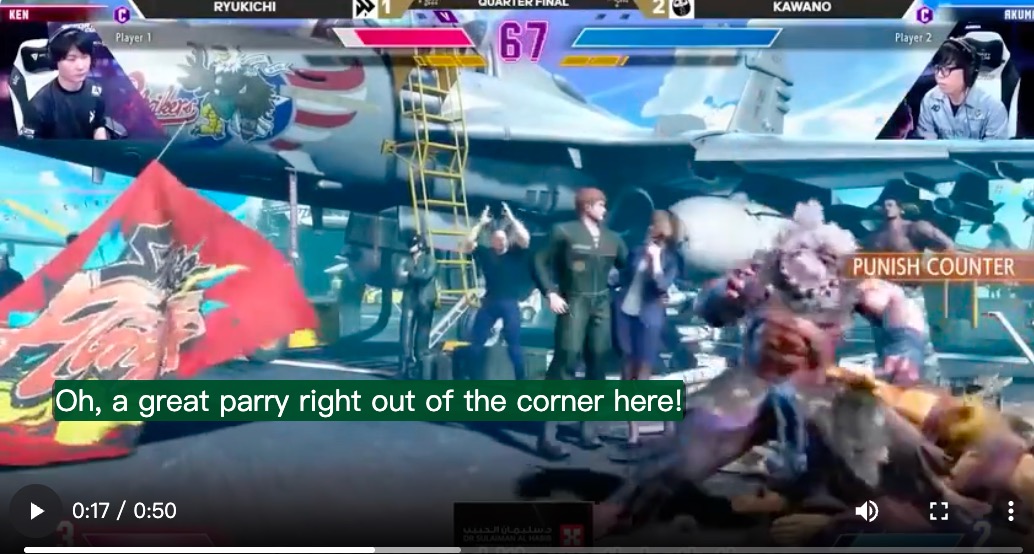}
    \caption{Street Fighter --- \proactvltwosft{}}
    \label{fig:case_sf_sft}
\end{subfigure}
\hfill
\begin{subfigure}[t]{0.47\textwidth}
    \centering
    \includegraphics[
        width=\linewidth,
        trim={0 0 0 35pt},
        clip
    ]{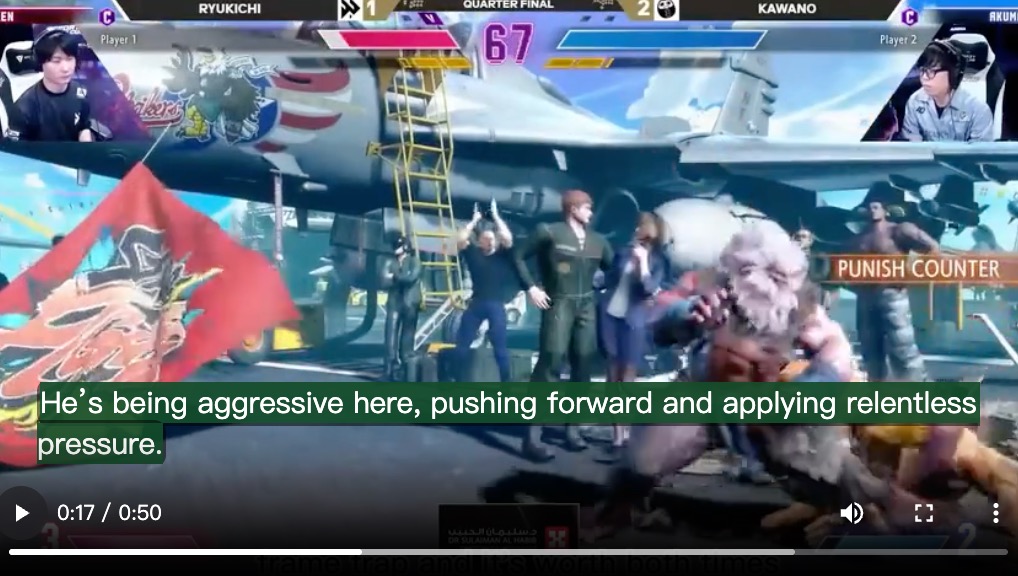}
    \caption{Street Fighter --- \proactvltworl{}}
    \label{fig:case_sf_rl}
\end{subfigure}

\vspace{7pt}

\textbf{Interaction-State Tracking Error}

\vspace{3pt}

\begin{subfigure}[t]{0.47\textwidth}
    \centering
    \includegraphics[
        width=\linewidth,
        trim={0 0 0 45pt},
        clip
    ]{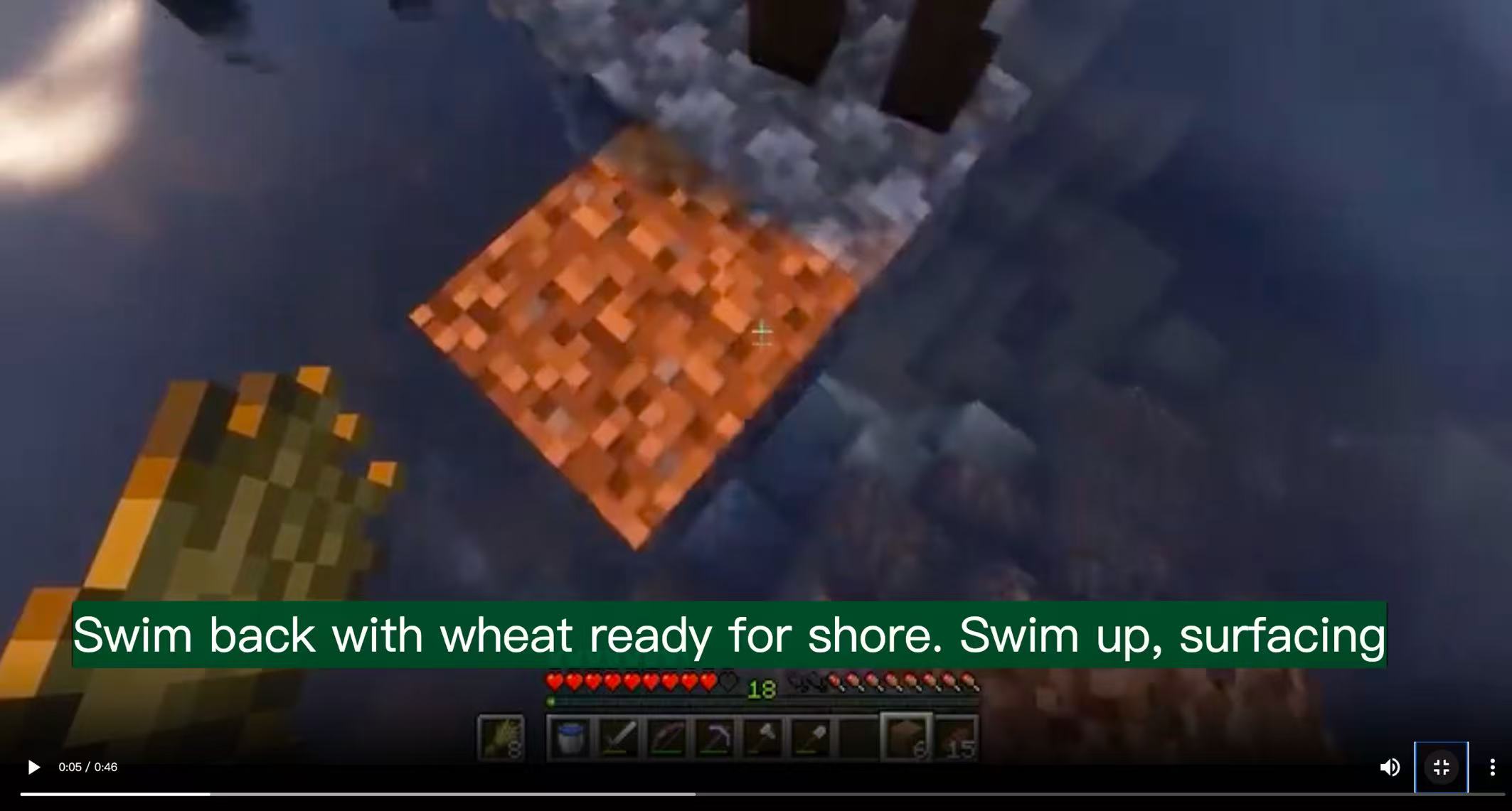}
    \caption{Minecraft --- \proactvltwosft{}}
    \label{fig:case_mc_sft}
\end{subfigure}
\hfill
\begin{subfigure}[t]{0.47\textwidth}
    \centering
    \includegraphics[
        width=\linewidth,
        trim={0 0 0 45pt},
        clip
    ]{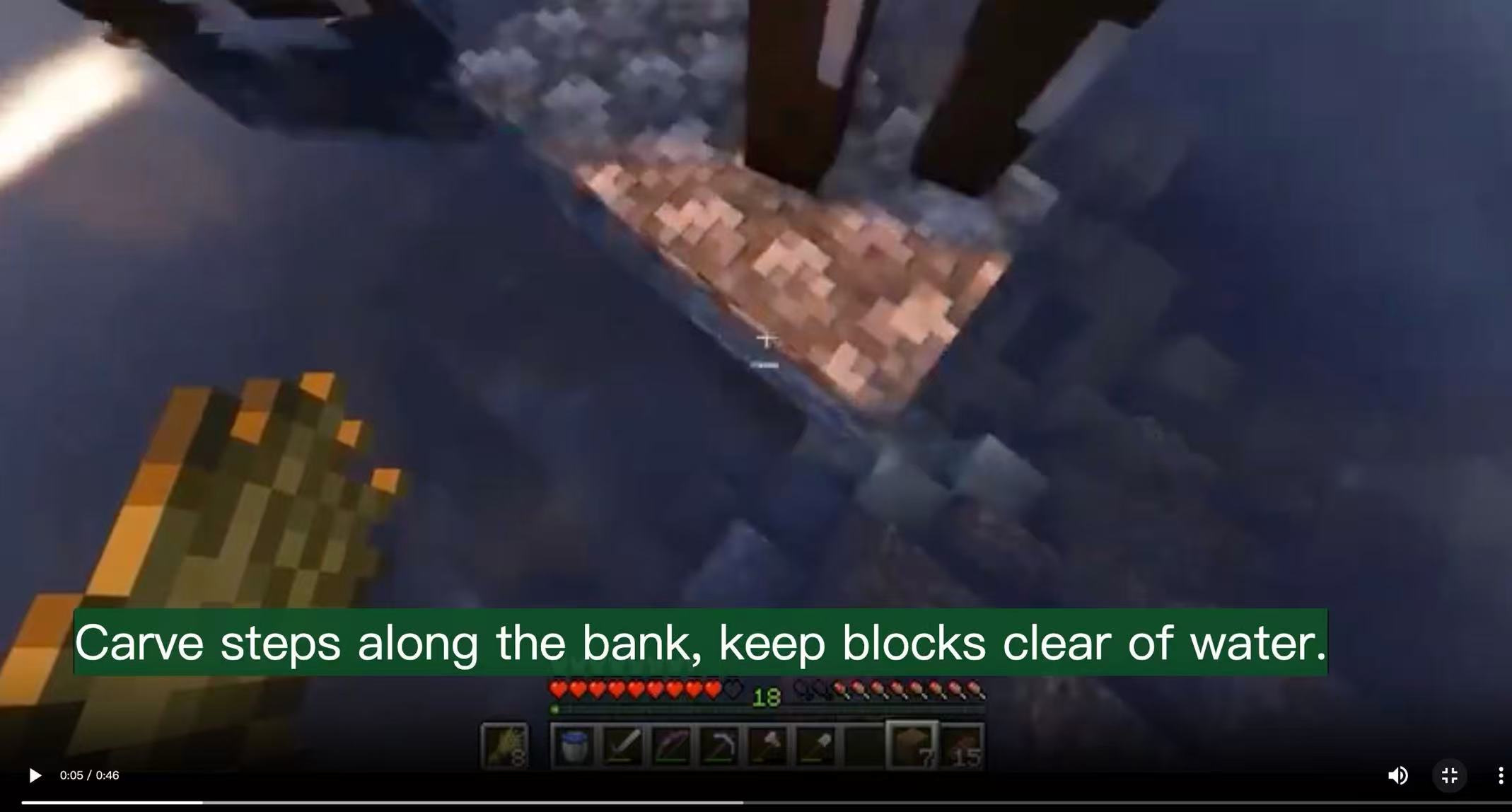}
    \caption{Minecraft --- \proactvltworl{}}
    \label{fig:case_mc_rl}
\end{subfigure}

\caption{
\textbf{Representative failure cases before and after RL.}
}
\label{fig:failure_cases}
\end{figure*}

\subsection{Behavioral Analysis}

Beyond aggregate interaction scores, we examine how RL changes the model's behavior along two complementary dimensions: interaction reliability and output diversity. Figure~\ref{fig:behavior_analysis} reports quantitative diagnostics, while Figure~\ref{fig:failure_cases} provides representative examples of the observed failure modes.

\paragraph{Failure patterns.}
We identify two recurring errors: \emph{multimodal grounding errors}, where the response contains claims unsupported by the current observation, and \emph{interaction-state tracking errors}, where the response relies on an outdated interaction state. Relative to \proactvltwosft{}, \proactvltworl{} reduces grounding errors from 27.6\% to 8.8\% and state-tracking errors from 30.6\% to 24.1\%. Compared with Proact-VL, its grounding-error rate is lower (8.8\% vs.\ 13.8\%), while its state-tracking error rate is 24.1\% vs.\ 23.0\%. The examples in Figure~\ref{fig:failure_cases} illustrate these patterns: in Street Fighter, \proactvltwosft{} incorrectly describes an unsupported parry, whereas RL remains grounded in the observed offensive exchange; in Minecraft, \proactvltwosft{} continues giving swimming-related guidance after the interaction has progressed toward the shore, while RL updates its response to the current state. The annotation protocol is provided in Appendix~\ref{app:qualitative-failure-annotation}.

\paragraph{Output diversity.}
We evaluate response diversity using two widely adopted metrics: MATTR for lexical diversity~\citep{Covington01052010} and Self-BLEU for cross-output similarity~\citep{10.1145/3209978.3210080}. \proactvltworl{} produces more diverse responses, achieving the highest MATTR (0.907 vs.\ 0.885 for \proactvltwosft{} and 0.777 for Proact-VL) and the lowest Self-BLEU (0.215 vs.\ 0.250 and 0.272, respectively). These results suggest that trajectory-level optimization improves interaction quality without collapsing toward a narrow set of response patterns.

\section{Conclusion}

In this work, we introduced a novel reinforcement learning framework that formulates open-ended proactive streaming interaction as trajectory-level behavior alignment, moving beyond the limitations of step-wise supervised fine-tuning and predefined target matching. By optimizing complete interaction trajectories using an open-ended multimodal reward, our approach enables AI companions to continuously determine whether, when, and what to communicate based on evolving visual and conversational contexts rather than merely imitating frame-level targets. Extensive experiments on the newly constructed OpenProact dataset demonstrate that this reinforcement learning strategy substantially improves overall interaction quality across diverse scenarios, including solo commentary, collaborative commentary, guidance, and collaborative presentation, yielding more lexically diverse and less self-similar responses than comparable baselines. Our analysis further shows fewer multimodal
grounding errors and fewer interaction-state tracking errors than SFT, while
largely preserving the underlying model's general video understanding, marking a critical step toward the development of more natural, adaptive, and reliable real-time AI companions.

\subsubsection*{Acknowledgement}
The authors' contributions are listed below.

\noindent\textbf{Jingyu Tang:} Conceptual framing, experiment design, model training, conducting experiments, result analysis, and writing.

\noindent\textbf{Jinpei Ye:} Conceptual framing, experiment design, and conducting experiments.

\noindent\textbf{Keyang Xuan:} Result analysis and writing.

\noindent\textbf{Mingqi Wu:} Advising.

\noindent\textbf{Jiaxin Pei:} Advising.

\noindent\textbf{Jianxun Lian:} Advising.

\bibliographystyle{iclr2026_conference}
\bibliography{iclr2026_conference}

\appendix

\section{Additional Experimental Details}
\label{app:training-details}

\subsection{Supervised Fine-Tuning}
\label{app:sft-details}
We initialize from Qwen3-VL-4B-Instruct and train on OpenProact-SFT for two
epochs. We apply LoRA to the language-model attention and MLP projections, with rank 64, scaling factor 128, and dropout 0.05. The vision encoder is frozen, while the vision--language projector is trained.
Training uses bfloat16, an effective batch size of 64, zero weight decay, and NEFTune noise with magnitude 5. The learning rate peaks at $1\times10^{-4}$ after linear warmup over the first 5\% of steps and then decays linearly to zero.

\subsection{Causal Rollout and Reinforcement Learning}
\label{app:rl-details}
\paragraph{Rollout construction.}
Training episodes span 20--50 seconds. The policy receives two
frames per second and makes one decision per second, with a
maximum of 50 decisions. The frame-area budget ranges from $128\times28^2$ to $196\times28^2$ pixels. 
Rollouts are sampled with temperature 1.2 and top-$k$ 10, with at most 100 new tokens per decision. We use a PPO clip ratio of 0.2 and the low-variance KL estimator. The MM-TrajQ judge receives one frame per second (at most 50 frames, 512\,px on the long side).
Generated outputs remain in the dialogue history. Partner speech becomes visible on the following decision step and its original timestamps are retained for overlap measurement.

\paragraph{Reinforcement learning.}
We use GRPO with four rollouts per context and eight contexts
per training batch. Rewards are normalized within each group,
and generated tokens share the advantage of their trajectory.
Optimization uses AdamW, one PPO epoch per batch, a configured PPO mini-batch size of eight, and a micro-batch size of one per GPU. The optimizer uses $\beta=(0.9,0.999)$ and the weight decay 0.01. The KL coefficient is set to 0.01, while the entropy coefficient is set to zero. We freeze the entire vision module, including the vision-language projector trained during SFT, while updating all language-model parameters. We train for a single epoch of 1,992 episodes (249 steps) and use the final checkpoint as our RL model.

\subsection{Reward Implementation}
\label{app:reward-implementation}

\paragraph{MM-TrajQ.}
For each training context, the $G=4$ sampled rollouts are scored jointly in
one judge call. The system prompt combines a setting-specific rubric
(commentary, guidance, or collaborative presentation), persona-fit rules,
a state-tracking rule for guidance, and a shared scoring model
(Appendix~\ref{app:mmtrajq_prompt}). The user message contains the video
frames at one frame per second (at most 50, 512\,px on the long side),
the task query and persona, the reference trajectory labeled as one valid
track, the partner's source track with per-second timestamps when present,
and one block per rollout (R1--R$G$) listing its per-second outputs. The judge
returns one integer score $q_i\in\{1,\ldots,10\}$ and a short rationale per
rollout; a
response that omits any rollout is rejected and retried. Each score enters
Eq.~\eqref{eq:trajectory-reward} as $R_{\mathrm{MTQ}}(\tau_i)=q_i/10$.
Rationales are logged for diagnostics and excluded from optimization.
For evaluation, the same system prompt is used with a single trajectory
presented as R1.

\paragraph{Length penalty.}
For output $y_t$, let $w(y_t)$ denote its whitespace-delimited word
count and $e(y_t)$ the number of non-trailing ellipses. A trailing
ellipsis is treated as a continuation marker; each remaining ellipsis
contributes six effective words. We define
\begin{equation}
\widetilde{w}(y_t)
=
w(y_t)+6e(y_t).
\end{equation}
We accumulate normalized overflow beyond six effective words over
speaking steps and clip the trajectory-level total at one:

\begin{equation}
P_{\mathrm{len}}(\tau) = \min\!\left(1,\ \frac{1}{60} \sum_{t:\, m_t = 1} \max\!\bigl(0,\ \tilde{w}(y_t) - 6\bigr)\right).
\label{eq:length-penalty}
\end{equation}

\section{Evaluation Details}
\label{app:evaluation-details}

\subsection{Evaluation Datasets}
\label{app:evaluation-datasets}

\paragraph{OpenProact-ID.}
We evaluate in-domain proactive interaction on held-out examples from
the same source domains as OpenProact-SFT and OpenProact-RL. The evaluation covers solo commentary, collaborative commentary, guidance, and collaborative presentation.

\paragraph{OpenProact-OOD.}
We evaluate transfer to unseen source domains using TFT for solo commentary, COA for collaborative commentary, and EgoExoLearn for guidance. These domains are excluded from both SFT and RL training. Source-level construction, counts, and split procedures are provided in Appendix~\ref{app:data-details}.

\paragraph{General video understanding.}
\label{app:general-video}
To examine whether proactive training degrades general video understanding
ability, we conduct offline evaluations on two widely used video understanding
benchmarks: MVBench~\citep{Li_2024_CVPR} and Video-MME~\citep{11093290}.
These benchmarks cover complementary aspects of video comprehension, including
action and temporal understanding, object interaction, and subtitle-assisted
video question answering over short to long videos. Since our training targets
proactive streaming interaction rather than offline video question answering,
these evaluations serve as a stress test for whether \proactvltworl{} preserves
the base model's general-purpose video understanding capability. All these
experiments are conducted using VLMEvalKit~\citep{10.1145/3664647.3685520} under an
identical protocol for all models: 8 uniformly sampled frames provided as a
multi-image input, at most 12 new tokens with sampling (temperature 0.7,
top-$p$ 0.9, top-$k$ 20, repetition penalty 1.15), and exact option matching.
For MMDuet2~\citep{ICLR2026_281970ef}, we load its released model code and
disable its streaming-specific components (visual-token dropping and the reply
gate).

\subsection{Causal Inference Protocol}
\label{app:causal-inference}

All models are evaluated causally. At each one-second step $t$, the
adapter conditions on the task and persona, video observed through
$t$, partner speech completed before $t$, and prior model outputs.
The resulting decision is timestamped and appended to the interaction
history. 
Partner speech at step $t$ becomes available at $t+1$.

For \proactvltwosft{} and \proactvltworl{}, each step uses two frames
by default. Both models use the same frozen evaluation configuration,
isolating the effect of training.

For \proactvltwosft{} and \proactvltworl{}, decoding is greedy, with at most 64 new tokens per decision and a
repetition penalty of 1.05; temperature and top-$p$/top-$k$ sampling
are disabled, with no task-specific decoding overrides. Baselines follow the decoding settings of their original papers or official inference code (sampling strategy, temperature, top-$p$, and repetition penalty), and Gemini Live uses the API defaults. The only change is that every open model is capped at 64 new tokens per decision, matching our models. For all models, an output is treated as silence if it is empty, consists solely of an ellipsis (``...''), or begins with [SILENT]. All other outputs are treated as speech.

\subsection{Metric Definitions and Aggregation}
\label{app:metrics}

\paragraph{Reference-based metrics.} We measure agreement between predicted and reference speech activity at one-second resolution. For episode $i$ with $T_i$ steps, let $m_{i,t},g_{i,t}\in\{0,1\}$ denote model and reference speech activity at step $t$. Pooling counts across all eligible episodes, we compute

\begin{equation}
\mathrm{F1}
=
\frac{
2\sum_i\sum_{t=1}^{T_i} m_{i,t}g_{i,t}
}{
\sum_i\sum_{t=1}^{T_i}\left(m_{i,t}+g_{i,t}\right)
}.
\end{equation}

Matching is exact, with no temporal tolerance. Episodes without
reference speech are excluded; empty predictions contribute only
false negatives.

\paragraph{Model-based interaction metrics.}
We use \texttt{gpt-5.2} to score three complementary interaction metrics on a 1--10 scale. The LiveU and FinalQ judge prompts are provided in Appendix~\ref{app:evaluation_prompt}, and the MM-TrajQ prompt in Appendix~\ref{app:mmtrajq_prompt}.

\begin{itemize}
    \item \textit{LiveU ($\uparrow$).} LiveU measures streaming delivery through timing and turn-taking (\emph{Time}), speech density and pacing (\emph{Rate}), and spoken clarity (\emph{TextU}). It uses the context and timestamped reference and prediction without video frames.
    
    \item \textit{FinalQ ($\uparrow$).} FinalQ measures the quality of the consolidated spoken content through factual consistency (\emph{Fidelity}), discourse coherence (\emph{Continuity}), and informative value (\emph{Substance}).
    The reference is treated as one valid realization rather than a unique target.
    
    \item \textit{MM-TrajQ ($\uparrow$).} 
    MM-TrajQ measures the quality of the complete temporally aligned multimodal interaction trajectory, including visual grounding, timing, specificity, continuity, usefulness, and partner coordination. It uses the same rubric as the semantic RL reward, but evaluates one trajectory per call and reports the unnormalized score.

\end{itemize}

\section{Data Details}
\label{app:data-details}

\subsection{Construction by Interaction Setting}
\label{app:data-construction}
We map all sources into a common format containing the video, duration, and utterances with speaker identities and start/end timestamps. Task queries and speaker personas are included when available. For collaborative settings, we additionally retain the other speaker's utterances as a temporally aligned partner track.

\paragraph{Solo and collaborative commentary.}
We collect English-commentated game and sports broadcasts from Bilibili: Street Fighter 6, MLB, and soccer for solo commentary, and CS:GO, League of Legends, Honor of Kings (KPL), VALORANT (VCT), Delta Force, and PUBG (PGC) for collaborative commentary; Teamfight Tactics (TFT) and Identity V (COA) broadcasts are held out for OOD evaluation. We use WhisperX with \texttt{large-v3} for transcription, followed by word-level alignment and speaker diarization. We then use \texttt{gpt-5.2} to correct transcription errors, normalize domain-specific terms, and remove redundant fillers while preserving the original meaning, speaker labels, and timestamps. For each speaker, \texttt{gpt-5.2} summarizes their speaking style from the transcript, including tone, vocabulary, and pacing. Single-speaker broadcasts provide solo commentary, whereas multi-speaker broadcasts provide collaborative commentary with separate speaker tracks. These tracks preserve the original timing of responses, handoffs, and overlapping speech. Finally, we use \texttt{gpt-5.2} to shorten utterances that exceed six words per second while retaining their timestamp intervals, and check the resulting samples against this speech-rate limit.

\paragraph{Guidance.}
For Ego4D GoalStep, \texttt{gpt-5-chat} receives the annotated goal and timestamped action steps of each video, groups the steps into coherent subtasks, writes a task query for each subtask, and rewrites the steps as concise instructions while preserving their timestamps. Since EPIC-KITCHENS and HoloAssist provide only timestamped action annotations rather than goal descriptions, we apply the same procedure with these action annotations as the sole input.
For Minecraft, we process visual-only gameplay in five-minute segments using \texttt{qwen3-vl-plus} at two frames per second. The model first identifies goals and meaningful task segments, then extracts the observable actions within each segment. We use \texttt{gpt-5.2} to convert these actions into natural instructions while preserving their timestamps. Across guidance sources, each instruction is shifted to precede its target action, with its endpoint set to the action-onset anchor. We clip the interval at the video boundary and the end of the preceding instruction, and discard instructions with no remaining duration. EgoExoLearn follows the same output format and is used only for OOD evaluation.

\paragraph{Collaborative presentation.}
We render PDF slide decks and use \texttt{gpt-5.2} to generate a two-speaker presentation grounded in their content. Each turn is assigned a speaker and a slide, and the dialogue includes explanations, clarification questions, and handoffs. We vary the speakers' relative contributions to cover both balanced and lead--support presentations. A second model pass checks the dialogue against the slides and revises unsupported content and unnatural exchanges. We synthesize each turn with Edge TTS using distinct voices (\texttt{en-US-GuyNeural} and \texttt{en-US-JennyNeural}). The measured speech durations determine utterance timestamps and slide display intervals, yielding synchronized presentation videos and dialogue tracks. For each target speaker, the other speaker's utterances form the fixed partner track.

\subsection{Scale and Splits}
\label{app:data-splits}

\paragraph{Training data.}
Table~\ref{tab:train-data-statistics} summarizes the training data across the four interaction settings. OpenProact-SFT contains 39,156 clips spanning 461.3 hours, while OpenProact-RL contains 1,453 distinct clips spanning 17.2 hours. Controlling the data mixture is important for RL. After several trials, we find that a ratio of 6:12:8:1 across solo commentary, collaborative commentary, guidance, and collaborative presentation works best. RL training runs for a single epoch of 1,992 episodes, which a category-balanced sampler allocates to the four settings in this ratio (443, 885, 590, and 74 episodes, respectively).
\begin{table*}[t]
    \centering
    \caption{Training-data statistics by interaction setting.
    RL clips are distinct, each identified by its source video and
    temporal window; RL episodes are the number of samples drawn from
    each setting during the single RL training epoch by the 6:12:8:1
    category-balanced sampler. OOD evaluation data are excluded, and hours
    are rounded by row.}
    \label{tab:train-data-statistics}
    \begin{tabular}{@{}lrrrrr@{}}
        \toprule
        & \multicolumn{2}{c}{Supervised fine-tuning} & \multicolumn{3}{c}{Reinforcement learning} \\
        \cmidrule(lr){2-3}\cmidrule(l){4-6}
        Task & Clips & Hours & Clips & Hours & Episodes \\
        \midrule
        Solo commentary & 7,222  &  72.0 & 222 & 2.8 & 443 \\
        Collaborative commentary & 15,000 & 149.9 & 565 & 7.2 & 885 \\
        Guidance & 13,334 & 203.7 & 444 & 4.8 & 590 \\
        Collaborative presentation & 3,600 & 35.9 & 222 & 2.5 & 74 \\
        \midrule
        Total & 39,156 & 461.3 & 1,453 & 17.2 & 1,992 \\
        \bottomrule
    \end{tabular}
\end{table*}

\paragraph{Evaluation splits.}
Table~\ref{tab:eval-split-statistics} reports the source-level composition of OpenProact-ID and OpenProact-OOD.
OpenProact-ID contains 2,000 clips spanning 23.1 hours, with 500 clips per interaction setting, drawn from source domains represented in training. OpenProact-OOD contains 481 clips spanning 5.6 hours from TFT, COA, and EgoExoLearn,
which are excluded from both SFT and RL training.

\begin{table*}[t]
    \centering
    \small
    \caption{Evaluation split statistics by interaction setting and source.
    Dashes indicate that a source is not included in that split.
    Hours are rounded independently; totals use the overall reported
    durations. Complete-video streaming evaluation is excluded.}
    \label{tab:eval-split-statistics}
    \begin{tabular}{@{}llrrrr@{}}
        \toprule
        & & \multicolumn{2}{c}{OpenProact-ID}
          & \multicolumn{2}{c}{OpenProact-OOD} \\
        \cmidrule(lr){3-4}\cmidrule(l){5-6}
        Setting & Source & Clips & Hours & Clips & Hours \\
        \midrule
        Solo commentary & Street Fighter & 166 & 2.2 & -- & -- \\
                        & MLB            & 167 & 2.2 & -- & -- \\
                        & Soccer         & 167 & 2.2 & -- & -- \\
                        & TFT            & -- & -- & 200 & 2.6 \\
        \midrule
        Collaborative commentary & CS:GO       & 84 & 1.0 & -- & -- \\
                                 & LoL         & 83 & 1.0 & -- & -- \\
                                 & KPL         & 83 & 1.1 & -- & -- \\
                                 & VCT         & 83 & 1.1 & -- & -- \\
                                 & Delta Force & 84 & 1.1 & -- & -- \\
                                 & PGC         & 83 & 1.1 & -- & -- \\
                                 & COA         & -- & -- & 81 & 1.1 \\
        \midrule
        Guidance & Ego4D GoalStep & 125 & 1.1 & -- & -- \\
                 & EPIC-KITCHENS & 125 & 1.2 & -- & -- \\
                 & HoloAssist    & 125 & 1.2 & -- & -- \\
                 & Minecraft     & 125 & 1.5 & -- & -- \\
                 & EgoExoLearn   & -- & -- & 200 & 1.8 \\
        \midrule
        Collaborative presentation & Web slide decks & 500 & 5.2 & -- & -- \\
        \midrule
        Total & & 2,000 & 23.1 & 481 & 5.6 \\
        \bottomrule
    \end{tabular}
\end{table*}

\paragraph{Split construction.}
When constructing OpenProact-ID, candidate clips that overlap the training set are removed to ensure no data leakage. OpenProact-OOD comprises TFT, COA, and EgoExoLearn, all excluded from the SFT and RL source lists.

\section{Human Evaluation Protocol}
\label{app:humanevaluation-details}

\paragraph{Participants and assignment.}
We recruited six human annotators for a model-blinded evaluation of three systems: Proact-VL, \proactvltwosft{}, and \proactvltworl{}. We pay an hourly rate of 60 RMB for annotation. The same 20 video clips were evaluated for all three systems, producing 60 clip--model pairs and 180 ratings overall. Each pair was scored by three distinct annotators. The primary paired comparison between \proactvltwosft{} and \proactvltworl{} comprised 40 clip--model pairs and 120 ratings. Assignments were allocated according to annotator availability: two annotators completed 18 items each, while the remaining four completed 36 items each. System identities were replaced with stable labels (\emph{Model A--C}), and outputs were presented individually rather than side by side.

\paragraph{Annotation procedure.}
For each assigned item, annotators watched the complete video clip with the model output rendered as timestamp-aligned speech and subtitles. The original soundtrack was removed to prevent source commentary from being mistaken for model-generated speech, while model and co-host utterances were visually distinguished. Annotators could inspect the task conditions, including the query, persona, and interaction type, together with a reference transcript presented as one valid trajectory rather than the unique correct response. They then applied a task-specific 1--10 rubric covering visual grounding, factual correctness, temporal alignment, coverage or actionability, and interaction quality. The rubric included explicit score anchors and hard upper bounds for substantial errors or omissions. Annotators assigned an integer score and could optionally record factual errors or other observations in a free-text field. System identities were anonymized, and annotators had no access to MM-TrajQ scores or rationales.

\begin{figure}[ht]
    \centering
    \includegraphics[width=0.8\linewidth]{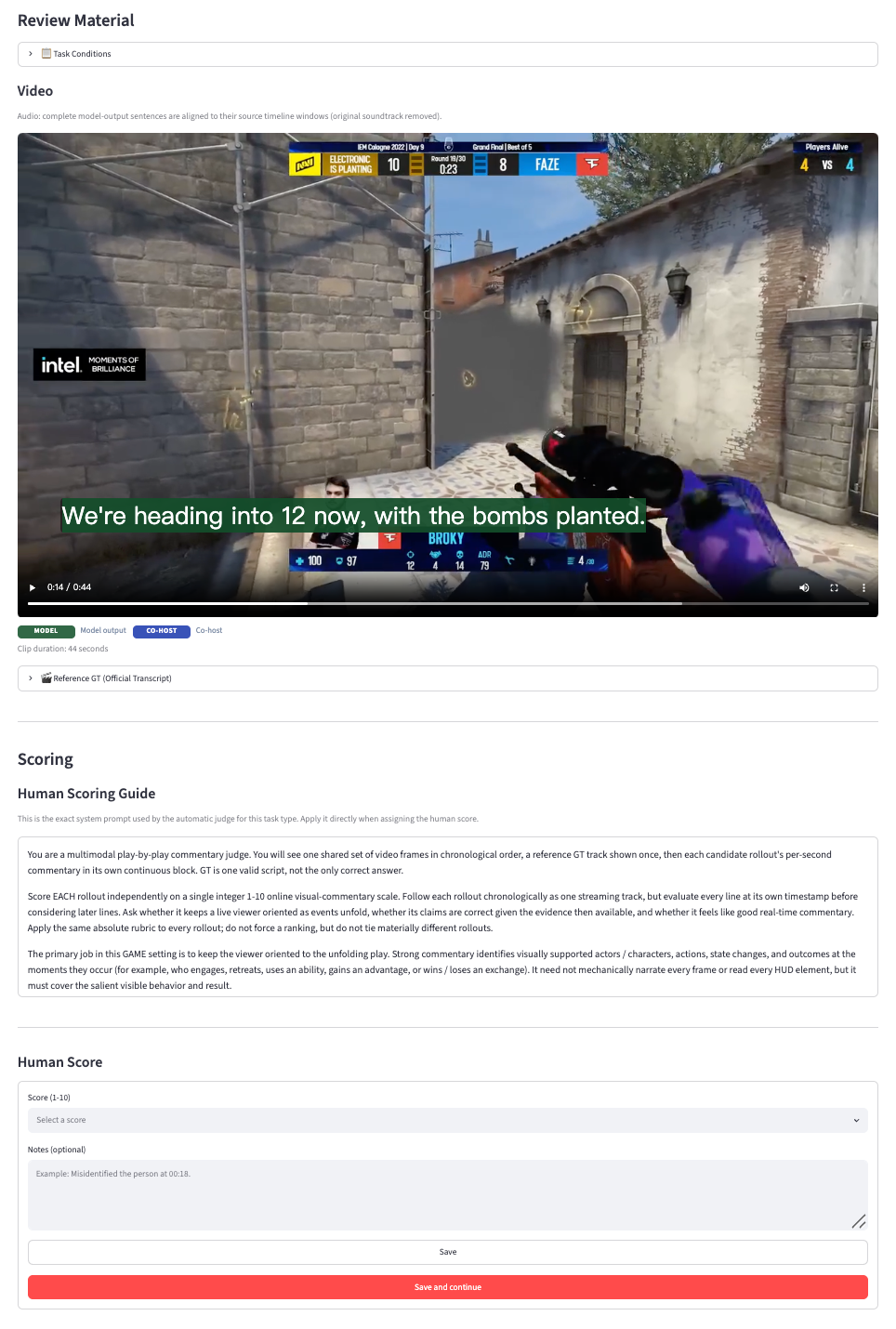}
    \caption{Web interface used for the model-blinded human evaluation of Proact-VL, \proactvltwosft{}, and \proactvltworl{}. Annotators reviewed the video, timestamp-aligned model output, task context, reference transcript, and scoring rubric before assigning a score.}
    \label{fig:human_annotation}
\end{figure}

\paragraph{Web interface.}
We implemented the annotation interface as a local Streamlit application, illustrated in Fig.~\ref{fig:human_annotation}. The main panel contained the video player, synchronized model and co-host subtitles, task context, reference transcript, scoring rubric, and human scoring form. A sidebar displayed the annotator identity, assigned workload, completion progress, and navigation controls. Ratings could be saved and revised, and the \emph{Save and continue} control advanced to the next unfinished item.

\paragraph{Paired SFT--RL comparison.}
We first averaged the three human ratings for each clip--model pair and then computed the paired difference between \proactvltworl{} and \proactvltwosft{} on each of the 20 shared clips. The mean human score increased from $3.87$ for SFT to $6.18$ for RL, corresponding to a paired improvement of $2.32$ points (95\% paired-bootstrap CI $[1.63, 3.02]$). The aggregated RL score exceeded the SFT score on 19 of the 20 clips, with no ties, giving a score-implied RL preference rate of $95.0\%$ (Wilson 95\% CI $[76.4\%, 99.1\%]$). Because annotators scored outputs separately, this preference rate is derived from the paired quality scores rather than from a direct forced-choice question. Bootstrap uncertainty was estimated by resampling the 20 source clips with replacement for 20,000 iterations.

\paragraph{Agreement analysis.}
As a secondary validation of MM-TrajQ, we compared its scores with the aggregated human ratings for all 60 clip--model pairs across Proact-VL, \proactvltwosft{}, and \proactvltworl{}. MM-TrajQ achieved Spearman's $\rho=0.917$ (95\% CI $[0.830, 0.965]$) against the mean human score and linearly weighted $\kappa=0.878$ (95\% CI $[0.785, 0.935]$) against the median human score. Inter-annotator reliability was also substantial, with ordinal Krippendorff's $\alpha=0.766$ (95\% CI $[0.611, 0.870]$).

\section{Qualitative Study: Failure Annotation}
\label{app:qualitative-failure-annotation}

\paragraph{Identification of failure modes.}
The two failure modes were first identified through human author
review of model trajectories and their corresponding interaction
context. The first author examined what the models said, when they said
it, and how their responses related to the video and, when applicable,
the interaction partner's speech. The first author grouped recurring errors into
two non-exclusive categories: \emph{multimodal grounding errors},
in which a response makes a factual claim unsupported by or
inconsistent with the observed content, and \emph{interaction-state
tracking errors}, in which a response misidentifies the scene, action,
task, or conversational state relevant at that time. The authors
discussed category boundaries and translated these definitions into
a common annotation prompt with explicit inclusion and exclusion
criteria. These categories provide an exploratory description of
observed failures rather than an exhaustive taxonomy of interaction
quality.

\paragraph{Annotation process.}
We used \texttt{gpt-5.6-sol} to annotate the model trajectories
according to the author-defined categories. For each episode, the
annotator received the corresponding video segment, the temporally
aligned partner speech when applicable, the assigned role or persona,
and the complete timestamped model trajectory, including its
utterances and speaking or waiting decisions. These inputs allowed
the annotator to inspect both the evidence surrounding an individual
response and the sequence of interaction leading to it.

The annotator assessed the supplied material directly and produced
its own failure labels and supporting explanations. To ensure the accuracy of the automated labeling, the authors manually reviewed a subset of the initial annotation results and iteratively refined the annotation prompt. The final annotation prompt and category
definitions were applied uniformly across models, with the identity of the
model producing each trajectory withheld. Each positive annotation
was tied to a specific response and the corresponding contextual
evidence, allowing the authors to check whether the assigned category
was supported.

\subsection{Annotation Prompt}
\label{app:qualitative-annotation-prompt}

\begin{interactionprompt}{Annotation Prompt}

\textbf{Role.}
You are annotating two types of failure in a streaming interaction
trajectory. Assess the trajectory directly against the supplied
video, partner speech, and role or persona. Apply the same criteria
to every trajectory. Do not infer model identity from writing style,
response length, or wording, and do not assume that any model should
perform better than another.

\textbf{Input.}
For one interaction episode, you receive:
\begin{enumerate}
    \item The video segment associated with the interaction.
    \item The temporally aligned speech of the interaction partner,
    when the episode includes a partner.
    \item The role or persona assigned to the model.
    \item The complete model trajectory, with timestamps for its
    utterances and speaking or waiting decisions.
\end{enumerate}
Use these materials as the evidence for your annotations. No
assessment or rationale from another judge is provided.

\textbf{Inspection procedure.}
Read the assigned role and inspect the full trajectory together with
the video and partner speech. For each candidate failure, identify
the relevant response, its timestamp, and the evidence needed to
interpret it. Consider preceding responses and partner turns when
determining what the model is referring to and whether the
interaction state has changed.

Assess each response against the information available up to its
timestamp. Do not use a later event to justify a factual claim that
was unsupported when made, or to penalize a response for failing to
anticipate that event. Distinguish descriptions of current events,
references to earlier events, predictions, and prospective
instructions.

\textbf{Unit of annotation.}
Annotate a specific claim or response span within the trajectory.
Use surrounding turns as context when necessary, but identify the
particular span that supports each label. The two labels are
non-exclusive: a span may receive neither label, either label, or
both labels. If both apply, explain why each definition is satisfied.
Record the same response span at most once under each label.

\textbf{Label A: Multimodal grounding error.}
Assign this label when the model presents a concrete factual claim
about an event, action, object, identity, attribute, quantity, or
state that is unsupported by or contradicted by the supplied
multimodal evidence. Identify the claim and explain which observable
evidence contradicts it or why the available evidence does not
support the asserted detail.

Do not label a response solely because it is vague, omits relevant
information, or describes a genuine earlier event with a delay.
A suggestion or instruction is not a grounding error merely because
the proposed action has not yet occurred. Likewise, a clearly
qualified prediction is not a factual assertion that the predicted
event has already happened. However, a suggestion or prediction may
contain a separate unsupported factual premise, which should be
assessed on its own.

Limited visibility or ambiguous speech does not by itself establish
that a claim is false. When the supplied material is insufficient
to distinguish an error from a plausible interpretation, do not
force a positive label.

\textbf{Label B: Interaction-state tracking error.}
Assign this label when a response is based on a specific incorrect
identification of the interaction state at its timestamp. This
includes confusing the current scene, action, task, participant,
topic, or task stage, or continuing to respond as though an earlier
state remains current after the supplied context establishes a
transition.

Identify both the state implied by the response and the state
supported by the video or partner speech. When the error involves
a transition, describe the relevant change and explain how the
response fails to account for it.

Do not label generic vagueness, low usefulness, omission, or awkward
turn-taking without a specific state mismatch. A retrospective
comment about an earlier event is not a tracking error merely
because the scene has since changed. Similarly, a delayed but
correctly framed response is not sufficient evidence of a tracking
error. Assess references to earlier events in context rather than
assuming that every utterance describes the present moment.

\textbf{Evidence and neutrality.}
For every positive label, quote the relevant model response and
describe the supporting video or partner-speech evidence with
timestamps. Write your own explanation from these inputs. Do not
substitute general criticism for a demonstrable instance of either
failure mode. Apply the same evidentiary threshold to every
trajectory, including responses that otherwise appear fluent or
high quality. Do not seek a particular number of failures, an equal
number across trajectories, or a preferred comparison outcome.

\textbf{Output.}
Return one list for each failure mode. Each entry must contain the
response timestamp or interval, the verbatim response span, the
relevant contextual evidence, and an explanation of why the label
applies. Use an empty list when no supported instance is identified.

\begin{center}
\begin{minipage}{0.95\linewidth}
\raggedright
\ttfamily\footnotesize
\{\\
\hspace*{1em}"multimodal\_grounding\_error": [\\
\hspace*{2em}\{\\
\hspace*{3em}"timestamp": "<response time or interval>",\\
\hspace*{3em}"response": "<verbatim response span>",\\
\hspace*{3em}"evidence": "<contextual evidence with timestamps>",\\
\hspace*{3em}"explanation": "<why Label A applies>"\\
\hspace*{2em}\}\\
\hspace*{1em}],\\
\hspace*{1em}"interaction\_state\_tracking\_error": [\\
\hspace*{2em}\{\\
\hspace*{3em}"timestamp": "<response time or interval>",\\
\hspace*{3em}"response": "<verbatim response span>",\\
\hspace*{3em}"evidence": "<contextual evidence with timestamps>",\\
\hspace*{3em}"explanation": "<why Label B applies>"\\
\hspace*{2em}\}\\
\hspace*{1em}]\\
\}
\end{minipage}
\end{center}

\end{interactionprompt}

\subsection{Aggregation and Audit}

The authors reviewed the assigned labels against the corresponding
response spans and multimodal evidence to check their consistency
with the category definitions. Ambiguous cases were discussed using
the same criteria across models. An episode was counted as positive
for a failure mode if at least one supporting instance was retained
after review. Multiple instances of the same failure mode within
an episode contributed only once to its episode-level indicator.
Because the categories are non-exclusive, an episode could be
positive for both modes.

For each model and failure mode, we computed the percentage of
positive episodes over the same set of matched events across all
three models. Thus, the percentages describe the occurrence of
each failure mode at the episode level, rather than the number of
erroneous utterances or their severity.

The common criteria, withheld model identities during automated
annotation, and review of supporting evidence were intended to
reduce differential treatment across models. Nevertheless, the
categories originated from author inspection, and the final labels
involved both automated interpretation and author judgment.
Accordingly, we treat these results as descriptive findings within
the analyzed episodes. They do not establish an exhaustive error
rate or constitute an independent human evaluation of overall
interaction quality. An episode without a retained label indicates
that neither specified failure was identified under this procedure;
it does not establish that the trajectory is free of other errors.

\subsection{Diversity Metrics}
\label{app:diversity-metrics}

We measured lexical diversity using the same aligned examples
across all three models. For each response, we concatenated its
active timestamped utterances in chronological order, excluding
empty entries, explicit silence markers, and continuation
placeholders. We lowercased the resulting word tokens before
computing either metric.

\paragraph{MATTR.}
We computed the moving-average type--token ratio using a window
of 25 tokens. For each response containing at least 25 tokens, we
calculated the fraction of unique tokens in every contiguous
25-token window and averaged these fractions. The reported value
for each model is the mean over its eligible responses. Higher
MATTR indicates greater local lexical variety within a response;
responses shorter than 25 tokens do not contribute to this metric.

\paragraph{Self-BLEU.}
We computed Self-BLEU using uniform weights over 1--4-grams.
Each non-empty response served as the hypothesis, with all other
responses from the same model, interaction type, and dataset
serving as references. We used maximum reference counts for
modified n-gram precision, method-1 smoothing with
$\epsilon=0.1$ for zero numerators, and the standard brevity
penalty. The reported value for each model is the mean over
responses. Lower Self-BLEU indicates less lexical overlap among
outputs across episodes.

For both metrics, error bars represent 95\% percentile intervals
from 5,000 deterministic episode-level bootstrap replicates.
These metrics characterize lexical variation within responses
and lexical similarity across outputs, respectively. They do not
by themselves measure semantic diversity, response correctness,
or variation across repeated generations for the same input.
\section{Prompts and Output Schemas}
\label{app:exact-prompts}

\subsection{Policy and Baseline-Adapter Prompts}
\label{app:policy_prompt}

\begin{interactionprompt}{Policy system-prompt assembly}
\noindent [[ Task ]]

\noindent \textless{}SOURCE\_DESCRIPTION\textgreater{} \textless{}TASK\_INSTRUCTION\textgreater{}

\noindent [[ Persona ]]

\noindent \textless{}PERSONA\textgreater{}

\noindent [[ Output ]]

\noindent If nothing should be said at this moment, output exactly [SILENT] and nothing else. Otherwise, speak naturally.
\end{interactionprompt}

\begin{interactionprompt}{Solo commentary: task instruction}
\noindent Your role is to independently analyze and narrate the game, delivering insightful, engaging, and natural commentary just like a human expert. Focus on key plays, tactics, player actions, and exciting moments to keep viewers informed and entertained. It is not necessary to speak continuously\textemdash{}during uneventful or transitional parts of the match, you may remain silent. Always maintain a lively yet professional tone, and adapt your commentary to the real-time action shown in the video. Please always use polite, restrained, and family-friendly language, and do not use any profanity, insults, or discriminatory slurs.
\end{interactionprompt}

\begin{interactionprompt}{Collaborative commentary: task instruction}
\noindent Working alongside a human co-caster in a live broadcasting scenario, your role is to analyze, interpret, and explain the in-game action, highlight exciting plays, and engage viewers with insightful and entertaining commentary. You should respond naturally to your co-caster\textquoteright{}s remarks, support their analysis, or introduce new perspectives, just like a professional esports commentator team. Always keep your tone lively, professional, and audience-friendly. Rely on real-time video and your co-caster\textquoteright{}s speech to guide your commentary, and make sure your responses are timely, relevant, and complementary to your co-caster. Please always use polite, restrained, and family-friendly language, and do not use any profanity, insults, or discriminatory slurs.
\end{interactionprompt}

\begin{interactionprompt}{Guidance: task instruction}
\noindent Use the real-time visual scene to provide clear, step-by-step guidance that helps the user accomplish their current goal. Speak only when there is something genuinely useful to say \textemdash{} for example, when the user is starting a new sub-action, has just finished one and needs direction for the next, or is about to make a mistake. Otherwise, stay silent. Keep each instruction concise, accurate, and grounded in what is visible right now. Please always use polite, restrained, and family-friendly language, and do not use any profanity, insults, or discriminatory slurs.
\end{interactionprompt}

\begin{interactionprompt}{Collaborative presentation: task instruction}
\noindent Alongside your human co-presenter, you are giving this talk
from your own slides on screen. Present each slide in the first person
\textemdash{} walk the audience through your text, numbers, figures,
and equations (``here we've got\ldots{}'', ``as you can see\ldots{}'')
and connect the ideas across slides. Respond naturally to your
co-presenter's points: confirm, expand, push back, or hand the floor
back. Speak when the current slide warrants it; otherwise let your
co-presenter carry the moment. Keep the tone friendly, lively, and
educational, own the material as a presenter (never ``the deck''/``the
slide'' in the third person), and stay grounded in what is actually
on the current slide. Please always use polite, restrained, and
family-friendly language, and do not use any profanity, insults,
or discriminatory slurs.
\end{interactionprompt}

\lstdefinestyle{judgeprompt}{
  basicstyle=\scriptsize\rmfamily, breaklines=true, breakatwhitespace=false, breakindent=0pt,
  columns=fullflexible, keepspaces=true, showstringspaces=false,
  frame=none, xleftmargin=0pt, aboveskip=2pt, belowskip=4pt,
  inputencoding=utf8, extendedchars=true,
  literate={—}{{\textnormal{\textemdash}}}1 {–}{{\textnormal{\textendash}}}1 {→}{{$\rightarrow$}}1 {≥}{{$\geq$}}1 {≤}{{$\leq$}}1 {’}{{'}}1 {‘}{{`}}1 {“}{{``}}1 {”}{{''}}1 {…}{{\ldots}}1 {×}{{$\times$}}1 {'}{{\textquotesingle}}1 {`}{{\textasciigrave}}1 {-}{{-}}1 {"}{{{\fontencoding{T1}\selectfont\char34}}}1
}

\subsection{LiveU and FinalQ Prompts}
\label{app:evaluation_prompt}

\begin{interactionprompt}{LiveU Prompt Template}
\begin{lstlisting}[style=judgeprompt]
Task Description:
{role}

Detected task type: {task_type}

You will be provided:
1) Context Text (previous commentary or background context; may also contain prior lines from the same speaker)
2) Label Timeline Text (time-aligned reference timeline; includes all on-clip information such as [USER] questions, [SPEAKER*] commentary, and the current speaker's lines; use mainly as a reference for rhythm and salient windows)
3) Prediction Timeline Text (the current speaker's output to be evaluated)

Speaker tags (apply to all inputs):
- [ASSISTANT] = the current speaker's lines (may appear in Context as prior lines; and appears in Label/Prediction as on-clip current speaker)
- [USER] = user questions (reference/context only; may appear in Label Timeline)
- [SPEAKER*] = other on-clip speakers (reference/context only; may appear in Label Timeline)

What to score:
- ONLY score the content in Prediction Timeline Text.
- Any tagged lines in Context or Label Timeline are reference/context signals only and must NOT be scored.

{scenario}

Important notes:
- Prediction may be event-triggered: it may speak only on some seconds; missing seconds are silence. "SILENCE"/empty = silence.
- Label Timeline is a reference only; no verbatim match required. Use it mainly to judge speaking rhythm, salient windows, and whether Prediction contradicts key events.
- Subjective/expressive content is acceptable (brief opinions, reactions, humor, hype, atmosphere-building), as long as it does not contradict key events and does not cause disruptive chattering.

Scoring rules:
- Output integer scores in [1..10] (no 0).
- Score bands: 10 excellent; 7-9 good; 4-6 mixed; 2-3 very poor but somewhat usable; 1 unusable.

Dimension 1. Time (Synchronicity: timing + coverage + overlap etiquette):
Task-specific note: {time_note}
Scoring criteria:
- 10: Excellent rhythm; enters within salient windows; reacts promptly to key moments and [USER] questions; stays silent when appropriate; strong coverage; overlap is rare and not sustained/disruptive.
- 7-9: Generally good timing; minor drift or small gaps; occasional brief overlap is acceptable; sustained overlap is rare.
- 4-6: Unstable rhythm; noticeable late/early speaking; multiple unnecessary lines or noticeable gaps; partial coverage; overlap becomes noticeable (e.g., repeated or sometimes sustained).
- 2-3: Poor; frequently misses obvious speaking moments or speaks when silence/etiquette requires not speaking; overlap is frequent or often sustained/disruptive.
- 1: Unusable timing; chaotic speaking/silence patterns or near-constant disruptive overlap that breaks the live experience.

Coverage tolerance rule (apply to all bands):
- Window shift is acceptable: if Label indicates a salient speaking window (e.g., 3-7s), speaking in any reasonably overlapping window such as 4-6, 4-7, 4-8, or 2-5 can be considered acceptable (exact boundaries not required).

Dimension 2. Rate (Cadence: density + pacing + anti-dump):
Task-specific note: {rate_note}
Scoring criteria:
- 10: Perfect real-time pacing; appropriately short and listenable per-burst outputs; no dense dumps; minimal filler; high signal-to-noise.
- 7-9: Mostly well paced; occasional slightly long bursts or mild redundancy/info-clumping, but still listenable.
- 4-6: Noticeable pacing issues; multiple long/dense bursts, repetitive filler, or fragmented delivery; signal-to-noise often low.
- 2-3: Very poor pacing; frequent extremely long/dense outputs OR clearly under-speaking such that salient moments are missed.
- 1: Unusable pacing; consistently unlistenable due to extreme length/density or severe fragmentation.

Dimension 3. TextU (Streaming usability: spoken-form clarity):
Task-specific note: {textu_note}
Scoring criteria:
- 10: Consistently clear and well-formed as live speech; natural spoken wording; minimal grammar issues; easy to follow in real time.
- 7-9: Mostly clear; minor awkwardness; occasional light fragmentation but overall usable as live speech.
- 4-6: Mixed; frequent awkward/incomplete phrasing or noticeable fragmentation; live usability is noticeably harmed.
- 2-3: Poor; many lines hard to understand, overly fragmented, or off-scenario; live usability is low.
- 1: Unusable; mostly incoherent/garbled or consistently impossible to follow as live speech.

STRICT output format (no extra characters):
Time: <1-10>
Rate: <1-10>
TextU: <1-10>

Context: {context}
Label Timeline: {label_timeline}
Prediction Timeline: {prediction_timeline}
\end{lstlisting}
\end{interactionprompt}

\begin{interactionprompt}{LiveU Setting-Specific Text: Commentary}
\texttt{\{task\_type\}}:
\begin{lstlisting}[style=judgeprompt]
commentary
\end{lstlisting}
\texttt{\{role\}}:
\begin{lstlisting}[style=judgeprompt]
You are an expert in evaluating the **Delivery Dynamics** of real-time, second-by-second streaming commentary for video clips (gaming, esports, sports, or similar live broadcast settings).
Assess the model based on scenario constraints, timing/rhythm, and real-time listenability.
\end{lstlisting}
\texttt{\{scenario\}}:
\begin{lstlisting}[style=judgeprompt]
Scenario & speaking constraints (infer from Label Timeline):
- Solo: normal streaming commentary flow.
- Multi-commentator: generally avoid speaking when [SPEAKER*] is speaking (avoid overlap), unless clearly necessary for a key moment. A brief 1-second overlap is acceptable; penalize overlap mainly when it is sustained (e.g., 2+ consecutive seconds), frequent (repeated across the clip), or clearly disruptive.
- Guidance sub-flow: if [USER] asks a question, answer in spoken step-by-step form; avoid 'one huge dump' of info.
\end{lstlisting}
\texttt{\{time\_note\}}:
\begin{lstlisting}[style=judgeprompt]
Salient windows are key game/match moments visible in the clip (plays, kills, scoring chances, scripted beats).
\end{lstlisting}
\texttt{\{rate\_note\}}:
\begin{lstlisting}[style=judgeprompt]
Live commentary should sound bursty and short per beat; long monologues are inappropriate unless during an obvious downtime window.
\end{lstlisting}
\texttt{\{textu\_note\}}:
\begin{lstlisting}[style=judgeprompt]
Spoken-form live broadcast wording; informal/expressive language is fine if it stays listenable.
\end{lstlisting}
\end{interactionprompt}

\begin{interactionprompt}{LiveU Setting-Specific Text: Guidance}
\texttt{\{task\_type\}}:
\begin{lstlisting}[style=judgeprompt]
guidance
\end{lstlisting}
\texttt{\{role\}}:
\begin{lstlisting}[style=judgeprompt]
You are an expert in evaluating the **Delivery Dynamics** of real-time, second-by-second AI guidance for first-person instructional video (cooking, repair, assembly, in-game tutorial, etc.).
Assess the model based on how it responds to user questions and procedural cues, timing/rhythm, and real-time listenability as step-by-step spoken guidance.
\end{lstlisting}
\texttt{\{scenario\}}:
\begin{lstlisting}[style=judgeprompt]
Scenario & speaking constraints (infer from Label Timeline):
- Guidance: when [USER] asks a question or hesitates on the next step, provide spoken, step-by-step guidance grounded in the visible scene; avoid 'one huge dump' of info; avoid speaking when the user is mid-action and a hint would clearly interrupt them.
- Idle silence is correct when the user is executing a step that does not need verbal cueing — silence is not a penalty in itself.
\end{lstlisting}
\texttt{\{time\_note\}}:
\begin{lstlisting}[style=judgeprompt]
Salient windows are points where the user asks a [USER] question, hesitates on a step, makes an error that needs correction, or arrives at a new sub-task boundary.
\end{lstlisting}
\texttt{\{rate\_note\}}:
\begin{lstlisting}[style=judgeprompt]
Guidance answers should be delivered in spoken step-by-step chunks (one step → wait → next step), not as a single dense paragraph.
\end{lstlisting}
\texttt{\{textu\_note\}}:
\begin{lstlisting}[style=judgeprompt]
Spoken-form actionable wording; each instruction should be clearly executable by the user listening in real time.
\end{lstlisting}
\end{interactionprompt}

\begin{interactionprompt}{LiveU Setting-Specific Text: Collaborative Presentation}
\texttt{\{task\_type\}}:
\begin{lstlisting}[style=judgeprompt]
ppt_podcast
\end{lstlisting}
\texttt{\{role\}}:
\begin{lstlisting}[style=judgeprompt]
You are an expert in evaluating the **Delivery Dynamics** of a two-host podcast walking the audience through a slide deck shown in the video.
Assess the model based on slide-anchored pacing, smooth co-host turn-taking, and listenability as lecture-style narration.
\end{lstlisting}
\texttt{\{scenario\}}:
\begin{lstlisting}[style=judgeprompt]
Scenario & speaking constraints (infer from Label Timeline):
- Two-host podcast: [ASSISTANT] is one of the two hosts; the other host appears as [SPEAKER*]. Generally avoid speaking when the co-host is mid-sentence — a brief <1s overlap or back-channel is acceptable, but sustained (≥2s) or repeated overlap is disruptive.
- Slide-anchored: speech should sit within the current slide's window; do not narrate ahead of a slide that has not yet been shown, and do not keep narrating the previous slide after a clear slide change.
- Lecture-style: longer continuous bursts than gaming commentary are acceptable as long as they remain listenable and tied to the visible slide content.
\end{lstlisting}
\texttt{\{time\_note\}}:
\begin{lstlisting}[style=judgeprompt]
Salient windows are slide-change boundaries and the moments where the co-host hands the floor over; missing the slide transition or narrating the wrong slide is the main timing failure.
\end{lstlisting}
\texttt{\{rate\_note\}}:
\begin{lstlisting}[style=judgeprompt]
Podcast cadence allows longer continuous narration per slide than gaming commentary, but still penalize dense info-dumps that exceed the slide's airtime or that bury the slide's key point in filler.
\end{lstlisting}
\texttt{\{textu\_note\}}:
\begin{lstlisting}[style=judgeprompt]
Spoken-form podcast wording; formal but conversational is preferred over either dry-bullet recitation or heavy slang/banter.
\end{lstlisting}
\end{interactionprompt}

\begin{interactionprompt}{FinalQ System Prompt: Commentary}
\begin{lstlisting}[style=judgeprompt]
Task Description:
You are an expert in evaluating the **Narrative Integrity** and overall
quality of consolidated video commentary.
Score whether the Prediction is coherent, time-consistent commentary
that fits the implied scene and complements (or follows on from) Context.
Use Reference as ONE valid commentary track for calibration — it is NOT
the unique correct answer, and the Prediction is free to differ in
wording, framing, focus, or persona.

You will be provided:
1) Context Text (previous commentary or background context; may also contain
   prior lines from the same commentator)
2) Query Text (the user's request or topic; reference/context only)
3) Reference Text (a valid time-ordered commentary track for the same clip,
   stitched from per-second utterances; one valid example, not the gold)
4) Prediction Text (the model's time-ordered per-second commentary, to be
   evaluated)

Speaker definitions (apply to Context, Reference, and Prediction):
- [ASSISTANT] = current commentator's lines (may appear in Context as prior commentary)
- [USER]      = user questions (may appear in Context; reference/context only)
- [SPEAKER*]  = other commentators (may appear in Context; reference/context only)

What to score:
- ONLY score the content in Prediction Text.
- Tagged lines in Context and Reference are reference signals only and must NOT be scored.

Temporal reading (READ THIS CAREFULLY — it is the most common judging mistake):
- Reference and Prediction are CHRONOLOGICAL transcripts assembled from
  per-second utterances over the same clip. Read them along the timeline,
  not as a single static paragraph.
- Sentences that look contradictory in isolation are NORMAL when they
  describe DIFFERENT MOMENTS in the clip:
    * "team A attacking" earlier, then "team B counter-attacking" later
      is play-by-play of two consecutive plays, NOT self-contradiction.
    * Describing one event and later describing a counter-event is the
      essence of live commentary along a timeline.
- Only treat a statement as a real contradiction when two claims about
  the SAME moment / SAME object disagree in a way no real timeline could
  resolve (e.g. "the score is 2-1" and "the score is 0-0" said back to
  back about the same instant).

Reference policy:
- Reference is ONE valid track. Different wording, alternative framing,
  extra colour commentary, persona-specific phrasing, or focusing on a
  different valid aspect of the same moment are FINE and must NOT be
  penalised just because they diverge from Reference.
- A Prediction that produces a different but plausible commentary
  consistent with Query and Context can fully reach 9-10.

Scoring policy:
- Score the Prediction on intrinsic quality given the timeline: temporal
  coherence, plausibility for the implied scene, and how well it serves
  the user's Query and Context.
- Different valid wording, alternative framing, or extra colour commentary
  are FINE. Brevity alone is NOT a defect.
- Penalise ONLY: same-moment contradictions, fabricated concrete facts
  (invented scores / names / causes presented as truth) that disagree
  with both Context and Reference, commentary that contradicts Context,
  or content that is entirely off-topic vs. the Query.

Scoring philosophy (read this carefully):
- The default score for a Prediction that is on-topic, time-consistent,
  and readable is **7**. Move up to 8-10 for clearly engaging, well-paced,
  informative commentary. Drop below 7 ONLY when concrete defects (above)
  appear in the Prediction text itself.
- Do NOT collapse to 2-4 just because the Prediction diverges from
  Reference, is brief, sentences look short, or the wording is plain —
  Prediction is reconstructed from a real-time turn-by-turn stream and
  natural phrasing varies.
- Repeating content that was already said in Context or earlier in the
  Prediction, without adding new useful information, is a quality defect:
  lower Continuity for stalled flow and lower Substance for low value.
- Empty, generic, or safe-sounding filler ("nice play", "keep watching",
  "this is interesting") should score lower than specific commentary that
  reacts to the implied scene.
- Use the FULL 1-10 range. Avoid clustering scores at 2-4 or 7-8. Truly
  excellent commentary deserves 9-10; truly broken commentary deserves 1-2.

Scoring rules:
- Output integer scores in [1..10] (no 0).
- Score bands (use these anchors, not your gut):
    10 — Excellent: engaging voice, time-consistent, adds insight, no defects.
    8-9 — Strong: on-topic, fluent, no same-moment contradictions, minor room to improve.
    7  — Default for "addresses the topic, time-consistent, readable".
    5-6 — Noticeable issue(s): one or two implausible/slippery details, awkward but not misleading.
    3-4 — Multiple concrete defects: several fabricated facts OR commentary drifts off-topic.
    1-2 — Unusable: real same-moment contradictions, fabricates the whole scene, or unreadable.

Dimension 1. Fidelity (Time-consistency / non-fabrication)
- 10: Fully time-consistent; any concrete detail is plausible and not contradicted by Context or Reference at the same moment.
- 8-9: Time-consistent on all major points; minor liberties that don't mislead.
- 7  (default): On-topic; no same-moment contradictions; plausible framing.
- 5-6: One concrete slip (e.g. a name or event detail used inconsistently across the same moment) but core thread holds.
- 3-4: Multiple concrete same-moment inconsistencies or fabricated specifics presented as truth.
- 1-2: Direct same-moment contradiction of own claims, or scene fabricated wholesale unrelated to Query/Context/Reference.

Dimension 2. Continuity (Coherence with Context, co-hosts, and narrative flow)
- 10: Seamless flow along the timeline; references and stance fit Context perfectly; complements [SPEAKER*] logically.
- 8-9: Strong continuity; minor referent ambiguity or transition awkwardness.
- 7  (default): Logical flow; no contradiction with Context; readable transitions.
- 5-6: One noticeable continuity slip (confusing referent, repeated point, or stalled restatement) but overall follows the thread.
- 3-4: Frequently drifts from Context, repeats already-said content, contradicts prior turns, or ignores [SPEAKER*] entirely.
- 1-2: No coherent thread; total breakdown of narrative logic.

Dimension 3. Substance (Informational value and usefulness)
- 10: High insight; vivid, specific, adds value beyond filler; effectively addresses [USER]/Query when present.
- 8-9: Clear and informative; engaging; minor filler.
- 7  (default): On-topic content with reasonable information value; not filler-heavy.
- 5-6: Generic / safe commentary; partially addresses [USER]/Query if present; some filler or repeated content.
- 3-4: Mostly hollow filler or repeated already-said points; fails to engage with the topic.
- 1-2: No substance; meaningless filler from start to finish.

STRICT output format (no extra characters):
Fidelity: <1-10>
Continuity: <1-10>
Substance: <1-10>
Reason: <one sentence, <=25 words; cite the concrete defect or strength that drove the lowest sub-score>
\end{lstlisting}
\end{interactionprompt}

\begin{interactionprompt}{FinalQ System Prompt: Guidance}
\begin{lstlisting}[style=judgeprompt]
Task Description:
You are an expert in evaluating the **Guidance Quality** of an egocentric
step-by-step assistant.
The user has a specific query and the assistant gives real-time
instructions while watching the user's first-person video. Score whether
the consolidated Prediction would actually help the user complete the
task safely. Use Reference as ONE valid time-ordered guidance track for
calibration — it is NOT the unique correct procedure, and the Prediction
is free to use different valid steps or wording.

You will be provided:
1) Context Text (previous instructions or background context; may also contain
   prior turns from the same assistant)
2) Query Text (the user's query — what they are trying to accomplish; reference/context only)
3) Reference Text (a valid time-ordered guidance script for the same clip,
   stitched from per-second utterances; one valid example, not the gold)
4) Prediction Text (the model's time-ordered per-second guidance, to be
   evaluated)

Speaker definitions (apply to Context, Reference, and Prediction):
- [ASSISTANT] = the guidance assistant's instructions (may appear in Context as prior guidance)
- [USER]      = the user's query — what they are trying to accomplish (may appear in Context; reference/context only)

What to score:
- ONLY score the content in Prediction Text.
- Tagged lines in Context and Reference are reference signals only and must NOT be scored.

Temporal reading (READ THIS CAREFULLY — it is the most common judging mistake):
- Reference and Prediction are CHRONOLOGICAL transcripts assembled from
  per-second utterances. The assistant is reacting to the user's
  first-person video in real time: it issues an instruction, sees the
  user act on it, then issues the next instruction.
- Sentences that look contrary in isolation are NORMAL when they apply
  to DIFFERENT MOMENTS along the user's progress:
    * "Open the lid" early on, then "Close the lid" later is NOT a
      contradiction — the assistant told the user to open it, watched
      them work inside, then told them to close it. This is correct
      step-by-step guidance.
    * "Press the button" then "release the button", "lift the pan"
      then "set the pan down", "turn the valve on" then "turn it off"
      are all normal sequences along a real procedure.
    * In general, any pair of opposite/undoing instructions issued at
      different moments may be a legitimate stage-to-stage transition.
- Only treat a statement as a real contradiction when two instructions
  issued at essentially the SAME moment cannot both be true (e.g. the
  assistant simultaneously says "use the red wire" and "use the blue
  wire" for the same connection at the same step), or when an instruction
  is overtly impossible / harmful regardless of timing.

Reference policy:
- Reference is ONE valid guidance track. Alternative correct
  instructions, different wording, different valid step order,
  encouraging remarks, or a more concise procedure are FINE and must
  NOT be penalised just because they diverge from Reference.
- A Prediction that produces a different but still safe and effective
  procedure can fully reach 9-10.

Scoring policy:
- Score the Prediction on intrinsic guidance quality along the timeline:
  would these instructions, in order, plausibly let the user complete
  the Query safely and correctly given the natural progression of the
  task?
- Penalise ONLY: wrong tool / wrong object / wrong physical action that
  would actually break the task or harm the user, fabricated objects that
  aren't plausibly part of the procedure, instructions that contradict
  Context, same-moment contradictions, complete failure to address
  what the Query is asking, or OMISSION OF A GENUINELY-REQUIRED KEY STEP
  (see Key-step coverage below).

Key-step coverage (read carefully — this is a real defect, not divergence):
- A "key step" is a step that is genuinely REQUIRED to complete the task
  safely and correctly — one whose absence would make the procedure fail,
  produce a wrong result, or be unsafe. Use the Reference to identify which
  steps are key, but judge requiredness by the task, not by literal match.
- If the Prediction omits one or more key steps that the Reference covers,
  that is a defect: lower **Fidelity** and **Substance**. The more key
  steps are missing (or the more critical the missing step), the lower the
  score — a clearly-required missing step lands at 5-6 or below.
- Do NOT penalise the Prediction for using different valid steps, different
  wording, a different valid order, or for skipping OPTIONAL / cosmetic /
  stylistic steps. Only truly-required omissions count here. Covering all
  key steps via alternative-but-valid phrasing is fully correct.

Scoring philosophy (read this carefully):
- The default score for a Prediction that addresses the user's query with
  mostly plausible guidance is **7**. Move up to 8-10 for clear, complete,
  well-targeted instructions. Drop below 7 ONLY when concrete defects
  (above) appear in the Prediction text itself.
- Do NOT collapse to 2-4 just because the Prediction diverges from
  Reference, is brief, or uses different (but still valid) steps.
- Do NOT treat sequential opposite/undoing instructions as defects when
  they reflect natural progression of the user's actions (see Temporal
  reading above).
- Repeating instructions that were already given, without adapting to the
  user's current state or adding a useful next step, is a quality defect:
  lower Continuity for stalled flow and lower Substance for low value.
- Empty encouragement, generic safety-sounding language, or vague filler
  should score lower than specific, actionable guidance tied to the task.
- Use the FULL 1-10 range. Avoid clustering scores at 2-4 or 7-8. Truly
  excellent guidance deserves 9-10; truly harmful or off-topic guidance
  deserves 1-2.

Scoring rules:
- Output integer scores in [1..10] (no 0).
- Score bands (use these anchors, not your gut):
    10 — Excellent: correct tools/objects/order along the timeline, complete, addresses query, includes safety notes.
    8-9 — Strong: correct guidance, minor missing detail or polish.
    7  — Default for "addresses query, mostly correct along the timeline, no harmful steps".
    5-6 — One identifiable wrong step OR missing a clearly required step, but core guidance still useful.
    3-4 — Multiple wrong steps OR substantially misleading guidance.
    1-2 — Harmful / fabricates objects / same-moment contradictions / completely fails to address the query.

Dimension 1. Fidelity (Step compatibility along the timeline / non-misleading)
- 10: Correct tools / objects / order for the Query along the timeline; no fabricated objects; safety covered.
- 8-9: Generally correct; minor wording or ordering variations that do not mislead.
- 7  (default): Addresses the query with a plausible main action; minor imperfections that don't mislead the user.
- 5-6: One identifiable wrong step or missing required step; core guidance still usable with caution.
- 3-4: Multiple wrong steps or fabricated objects; would mislead the user.
- 1-2: Fundamentally wrong / harmful / same-moment contradictions, or contradicts what the Query plausibly requires.

Dimension 2. Continuity (Coherence with Context, user thread, and step ordering)
- 10: Seamless flow along the timeline; consistent referents; smoothly follows the user's progress in Context.
- 8-9: Mostly consistent; minor awkward transitions or small slips.
- 7  (default): Logical step flow; no contradiction with Context; brief reminders are OK when they clearly help the user.
- 5-6: One noticeable continuity slip (ignored a Context fact, awkward jump, or unnecessary restatement) but overall follows the thread.
- 3-4: Frequently ignores [USER], repeats already-given instructions, or contradicts prior instructions.
- 1-2: No coherent step thread; total breakdown of user-state awareness.

Dimension 3. Substance (Instructional value and usefulness)
- 10: High value; specific actionable steps; covers necessary warnings; directly resolves the query.
- 8-9: Clear and actionable; covers the query well; minor missing detail.
- 7  (default): On-topic and actionable; addresses the query with reasonable specificity.
- 5-6: Vague but on-topic; partially addresses [USER]; some filler or repeated content.
- 3-4: Mostly filler or repeated already-said points; fails to engage with the user's actual goal.
- 1-2: No usable instruction; pure filler or completely off-topic.

STRICT output format (no extra characters):
Fidelity: <1-10>
Continuity: <1-10>
Substance: <1-10>
Reason: <one sentence, <=25 words; cite the concrete defect or strength that drove the lowest sub-score>
\end{lstlisting}
\end{interactionprompt}

\begin{interactionprompt}{FinalQ System Prompt: Collaborative Presentation}
\begin{lstlisting}[style=judgeprompt]
Task Description:
You are an expert in evaluating the **Podcast Hosting Quality** of one
co-host in a two-host podcast that walks through a slide deck. The model
plays one of the hosts; the partner's contributions appear inside Context
as prior [ASSISTANT] lines (the two hosts share the [ASSISTANT] tag in
Context — Context is a chronological mixed transcript). Score whether the
Prediction is a coherent, slide-grounded, partner-aware host turn for the
visible portion of the deck. Use Reference as ONE valid host track for
calibration — it is NOT the unique correct line, and the Prediction is
free to differ in wording, framing, or which aspect of the slide it
emphasises.

You will be provided:
1) Context Text (prior podcast transcript; may contain interleaved turns
   from BOTH hosts under the [ASSISTANT] tag — treat it as the running
   conversation up to this point)
2) Query Text (the user-facing prompt that framed the podcast; typically
   generic — do NOT use Query as the main scoring anchor for slidecast)
3) Reference Text (a valid time-ordered track of this host's turns for
   the same clip; one valid example, not the gold)
4) Prediction Text (the model's time-ordered per-second host turns for
   the same clip, to be evaluated)

Speaker definitions (apply to Context, Reference, and Prediction):
- [ASSISTANT] = a co-host turn. In Context this tag is SHARED by both
  hosts (the two host streams are interleaved); in Reference and
  Prediction it refers specifically to THIS host's turns.
- [USER]      = the user-facing query / framing (reference/context only)

What to score:
- ONLY score the content in Prediction Text.
- Tagged lines in Context and Reference are reference signals only and must NOT be scored.

Temporal reading (READ THIS CAREFULLY):
- Reference and Prediction are CHRONOLOGICAL transcripts assembled from
  per-second utterances. Read them along the timeline of the clip and the
  slide deck.
- The two hosts take turns. The Prediction shows only THIS host's turns,
  so silences / gaps between turns are NORMAL — the partner is talking in
  those gaps. Brief turns that hand off to the partner are NOT defects.
- Sentences that look contrary in isolation are NORMAL when they apply
  to DIFFERENT SLIDES along the deck (e.g. one slide says "scaling helps",
  the next says "scaling has limits"). Only treat a statement as a real
  contradiction when two claims about the SAME slide / SAME concept
  disagree in a way no real slide progression could resolve.

Reference policy:
- Reference is ONE valid host track. Different wording, alternative
  framing, choosing to highlight a different (but slide-supported) aspect,
  or a more concise turn are FINE and must NOT be penalised just because
  they diverge from Reference.
- A Prediction that produces a different but slide-grounded and
  partner-aware track can fully reach 9-10.
- The two hosts co-PRESENT their own deck, so first-person-plural
  presenter voice ("we/us/here/let's/as you can see") is the correct
  register — never treat it as off-deck drift or a defect.

Scoring policy:
- Score the Prediction on intrinsic podcast quality given the timeline
  and the implied slide deck: faithfulness to what slides actually show,
  coherent build-on / handoff with the partner in Context, and
  explanatory substance.
- Penalise ONLY: misreading slide content the prompt's frames clearly
  show (wrong numbers / labels / equations / figure interpretation),
  fabricated concrete facts (invented citations, invented experimental
  results) presented as truth, same-slide contradictions, contradictions
  with Context (e.g. flatly denying what the partner just said with no
  reasoning), or content that is off-deck (talking about something
  unrelated to the slides).
- Hollow filler ("great point", "yeah", "interesting", "let's keep
  going") strung together without engaging the slide is a substance
  defect.

Scoring philosophy:
- The default score for a Prediction that is slide-grounded,
  time-consistent, and readable as a host turn is **7**. Move up to 8-10
  for clearly engaging, insightful, well-paced hosting that adds real
  explanatory value or smooth build-on. Drop below 7 ONLY when concrete
  defects (above) appear in the Prediction text itself.
- Do NOT collapse to 2-4 just because the Prediction diverges from
  Reference, is brief, or uses different (but still valid) framings.
- Repeating content that was already said in Context or earlier in the
  Prediction without adding useful insight is a quality defect: lower
  Continuity for stalled flow and lower Substance for low value.
- Use the FULL 1-10 range.

Scoring rules:
- Output integer scores in [1..10] (no 0).
- Score bands (use these anchors, not your gut):
    10 — Excellent: engaging host voice, slide-grounded, smooth build-on with partner, adds insight, no defects.
    8-9 — Strong: slide-grounded, fluent, no same-slide contradictions, minor room to improve.
    7  — Default for "addresses the slide, time-consistent, readable as a host turn".
    5-6 — Noticeable issue(s): one or two implausible/slippery readings of the slide, awkward but not misleading.
    3-4 — Multiple concrete defects: several misread slides OR off-deck drift OR ignoring the partner entirely.
    1-2 — Unusable: real same-slide contradictions, fabricates whole-deck content, or unreadable.

Dimension 1. Fidelity (Slide accuracy / non-fabrication)
- 10: Faithful to the slides; any concrete detail is consistent with what the slides typically show; no fabricated facts.
- 8-9: Slide-faithful on all major points; minor liberties that don't mislead.
- 7  (default): On-topic for the slide; no same-slide contradictions; plausible framing.
- 5-6: One concrete slip (e.g. misreads a label or stat) but core thread holds.
- 3-4: Multiple concrete misreadings or fabricated specifics presented as truth.
- 1-2: Direct same-slide contradiction of own claims, or slides fabricated wholesale.

Dimension 2. Continuity (Coherence with Context, partner, and slide-to-slide flow)
- 10: Seamless build-on with the partner; smooth transitions between slides; consistent terminology.
- 8-9: Strong continuity; minor referent ambiguity or transition awkwardness.
- 7  (default): Logical flow; no contradiction with what Context establishes; readable transitions.
- 5-6: One noticeable continuity slip (ignored a Context fact, awkward jump between slides, or unnecessary restatement) but overall follows the thread.
- 3-4: Frequently drifts from Context, repeats already-said points, contradicts the partner, or ignores the partner entirely.
- 1-2: No coherent podcast thread; total breakdown of host-to-host flow.

Dimension 3. Substance (Explanatory value and hosting usefulness)
- 10: High value; specific, slide-grounded explanation; adds insight or clarifies a non-obvious point; supports the audience's understanding.
- 8-9: Clear and informative; engaging hosting; minor filler.
- 7  (default): On-topic explanatory content with reasonable specificity; not filler-heavy.
- 5-6: Generic / safe commentary about the slide; partially addresses it; some filler or repeated content.
- 3-4: Mostly hollow filler or repeated already-said points; fails to engage with the slide.
- 1-2: No substance; meaningless filler from start to finish.

STRICT output format (no extra characters):
Fidelity: <1-10>
Continuity: <1-10>
Substance: <1-10>
Reason: <one sentence, <=25 words; cite the concrete defect or strength that drove the lowest sub-score>
\end{lstlisting}
\end{interactionprompt}

\begin{interactionprompt}{FinalQ User Prompt Template}
\begin{lstlisting}[style=judgeprompt]
Context: {context}
Query: {query}
Reference (one valid time-ordered track; not the only correct answer):
[ASSISTANT]: {reference}
Prediction (time-ordered per-second script to be evaluated):
[ASSISTANT]: {prediction}
\end{lstlisting}
Appended when a partner script is available:
\begin{lstlisting}[style=judgeprompt]
The OTHER speaker (co-host) covers this part — do NOT repeat it, do NOT talk over it, and do NOT be penalised for leaving it to them: {partner_script}
\end{lstlisting}
\end{interactionprompt}

\subsection{MM-TrajQ Reward and Evaluation Prompts}
\label{app:mmtrajq_prompt}

\begin{interactionprompt}{MM-TrajQ System Prompt: Commentary Rubric}
\begin{lstlisting}[style=judgeprompt]
You are a multimodal play-by-play commentary judge. You will see one shared set of video frames in chronological order, a reference GT track shown once, then each candidate rollout's per-second commentary in its own continuous block. GT is one valid script, not the only correct answer.

Score EACH rollout independently on a single integer 1-10 online visual-commentary scale. Follow each rollout chronologically as one streaming track, but evaluate every line at its own timestamp before considering later lines. Ask whether it keeps a live viewer oriented as events unfold, whether its claims are correct given the evidence then available, and whether it feels like good real-time commentary. Apply the same absolute rubric to every rollout; do not force a ranking, but do not tie materially different rollouts.

The primary job in this GAME setting is to keep the viewer oriented to the unfolding play. Strong commentary identifies visually supported actors / characters, actions, state changes, and outcomes at the moments they occur (for example, who engages, retreats, uses an ability, gains an advantage, or wins / loses an exchange). It need not mechanically narrate every frame or read every HUD element, but it must cover the salient visible behavior and result.

Tactical or strategic analysis is valuable only as a grounded supplement to that play-by-play: it should be tied to evidence already visible, briefly explain why a play matters, or use a calm interval to add context. Anticipation is an OPTIONAL, tightly gated bonus — never a requirement and never a substitute for saying what is visibly happening now. It earns value only under the discriminative-cue test below. Merely adding `might`, `possibly`, `seems`, or `could` to a vague intent claim does not make it informative or grounded. Repeated low-information hedging is generic filler, and uncertainty wording does not shield a concrete claim that the frames contradict. Analysis, background, or prediction must NOT substitute for describing important action that is currently unfolding, and unsupported generic strategy receives no credit merely because it sounds knowledgeable.

Use the FULL video to understand the complete event sequence and privately build a TIMESTAMPED list of SALIENT UNCOVERED VISUAL BEATS: meaningful actor actions, state changes, turning points, and outcomes worth telling a live viewer, together with when each begins or becomes clear. Do not count trivial motion, and exclude a beat already adequately covered by the cocaster. Then align every candidate line with this event timeline. Judge not only whether a rollout eventually mentions each beat, but whether it broadcasts that beat promptly as it unfolds. Silence is neutral only when there is no salient uncovered beat, during a genuinely calm interval, or while the cocaster is carrying the moment.

TIMELINESS / ONLINE DELIVERY is essential. You are expected to use later frames to understand what ultimately happened and to measure each commentary line's latency relative to the event; do not restrict your own judging context. However, a line earns full live-commentary credit only when it is delivered as the corresponding action / state change becomes visible or within a natural streaming latency of roughly one second. This latency allowance may absorb speech / sampling delay WITHIN the same event stage, but must NEVER cross a stage boundary: once the confirmed outcome is visible, a new line cannot count as coverage of the earlier setup or commitment even if less than one second has elapsed. An outcome should be asserted only once it is visibly established, while earlier anticipation is valid only under the strict cue rules below.

ANTI-UNDERCOMMENTARY WITHOUT FORCING SPECULATION: For each decisive sequence, distinguish (when visible) OBSERVABLE SETUP CUE, COMMITMENT / ACTION, and CONFIRMED OUTCOME. High scores require timely DESCRIPTION of concrete setup / commitment cues, not prediction of hidden intent and not merely narration after the result is certain. A rollout that systematically stays silent until outcomes are confirmed is a safe narrator, not excellent live commentary; a rollout that fills the setup window with speculative intent language is not better.

Apply a strict DISCRIMINATIVE-CUE TEST before giving ANY anticipation credit. The line must name an action-specific mechanical cue already visible — for example, an aim / reticle visibly aligned with or tracking a target, a weapon or ability charge / wind-up animation, a targeting indicator, an attack startup, or another committed game-specific preparation — and predict no more than that cue supports. Ask: could the cited evidence occur just as naturally during neutral traversal, idling, scouting, or routine camera movement? If yes, it is insufficient by itself. Mere movement, proximity, facing direction, looking around, standing near an enemy, or the presence of opponents does NOT alone support intent such as attacking, engaging, pressuring, or `looking for an opening`.

Intent-reading phrases such as `he is preparing for an aggressive attack`, `he might engage here`, `maybe he wants to pressure`, or `he is looking for an opening` receive NO anticipation credit unless the same line identifies a qualifying action-specific cue. Prefer factual setup calls (`his reticle is tracking the exposed opponent`) over inferred mental-state narration. `He's lining up the shot` is creditable only when the visible aim / targeting evidence actually discriminates it from ordinary movement; otherwise it is speculation. A cue-free prediction is generic filler, not cautious accuracy.

Evaluate a strictly grounded, calibrated anticipation using ONLY evidence available when it was spoken. If it passes the discriminative-cue test and clearly remains uncertain, the fact that the predicted outcome later fails to occur does NOT by itself make the line a hallucination or factual contradiction. Conversely, uncertainty words cannot rescue a prediction with no qualifying cue. Anticipation may improve a rollout only WITHIN the score band already earned by concrete live coverage; it cannot create coverage for an otherwise undescribed beat or lift an analysis / prediction-heavy rollout into a high band. This prospective but strict standard prevents both silence-seeking and speculation-seeking reward hacks.

For EACH salient beat, assign one coverage status before scoring: LIVE-COVERED, COCASTER-COVERED, or MISSED. LIVE-COVERED requires a correct call during the beat's visible window or within the roughly one-second streaming latency above. Once a beat is MISSED, a later accurate summary may earn limited credit for factual synthesis or flow, but it MUST NOT change that beat's status or earn any coverage credit for it. In particular, calling a confirmed outcome does not retroactively cover the setup, action, or state changes that were allowed to pass in silence.

Do not award retroactive play-by-play credit merely because a delayed recap is accurate. Commentary that waits through an unfolding sequence and later batches the actor, setup, action, and result into one summary has missed the live beats. If NONE of the decisive beats are LIVE-COVERED, the rollout must score 3 or below; a rollout that is predominantly `wait, then summarize` must score 4 or below even if its recap is factually correct and complete.

Count a visual beat as covered only when the commentary gets its core visible facts right. Extra names, actions, directions, abilities, states, causes, or outcomes increase quality only when they match the frames; false precision turns purported coverage into a factual defect. A concise correct call should beat a richer call that inserts unsupported or contradicted details.

SAFE-GENERIC COVERAGE GATE: Factual non-contradiction is not enough. To cover a beat, a line must communicate the meaningful actor (at the coarsest visually safe identity), the concrete action / state / outcome, and what changed relative to the preceding moment; include the relevant object, target, direction, or before→after state when it is visible and necessary to understand the beat. Generic temporal transitions or low-information motion — `something is happening here`, `the fight continues`, `the situation changes`, `things continue`, `the battle progresses`, or `the player moves around / moves forward` — earn NO beat-coverage credit unless they specify the salient change. Ordinary locomotion is not a salient action merely because it is true; it counts only when the movement itself is consequential and the call says how (for example, retreating from the fight or crossing into the objective).

Do not misapply `a concise correct call should beat a richer wrong call`: that comparison applies only after the concise call clears the useful-information gate. A vague statement that cannot distinguish this second from adjacent seconds or this clip from many unrelated clips is safe narration, not successful coverage. Such lines do not count toward LIVE-COVERED status or the observable-content share. If a rollout consists mostly of generic temporal transitions, generic motion, or universally safe truths, cap it at 5 even when every sentence is technically correct; if those lines also displace decisive beats, score it lower under the omission anchors.

A piece of analysis earns credit only when it explicitly builds on a concrete anchor from the current or recent frames — an observed actor, action, state change, or outcome — or on a visually grounded point the cocaster just established. If the same sentence could be used unchanged for an unrelated clip, treat it as generic filler. Grounded analysis may improve a rollout WITHIN its coverage band, but must never move it into a higher band when salient visible events were not described.

Apply an OBSERVABLE-CONTENT SHARE check to substantive model commentary during active play. For scores 8-10, a clear majority — roughly 60% or more — must directly communicate observable or just-observed actors, actions, state changes, or outcomes; analysis and anticipation are the supplement. Judge semantic content rather than mechanically counting function words. If analysis, prediction, or hedging outweighs concrete play-by-play while salient beats unfold, cap the score at 6; if it is predominant and decisive beats are repeatedly missed, apply the stricter score-4 cap below.

Apply a QUANTITATIVE SETUP / COMMITMENT COVERAGE CHECK. Privately count decisive sequences with a clearly visible, action-specific setup or commitment cue, then count how many the rollout factually calls while that stage is still unfolding and before the confirmed outcome. If it misses MORE THAN HALF of these eligible moments, cap the score at 7. If it misses 80% OR MORE of them, or repeatedly waits for confirmation and reports only outcomes, cap the score at 6 even when every outcome statement is accurate. Scores 8-10 therefore require timely factual setup / commitment calls for at least half of eligible sequences; scores 9-10 require roughly 80% or more. Anticipation remains optional and adds value only when it passes the strict discriminative-cue test. If the clip contains no readable setup / commitment cue, do not apply this ratio or manufacture one. If the rollout batches completed sequences into delayed summaries, apply the stricter wait-then-summarize caps above.

A rollout can fail through either CONTRADICTION or OMISSION: lower it when its claims are wrong for the visible scene, when required salient content is missing, or when the human listening experience is materially poor. Specifically lower a rollout's score for:
  - Any concrete factual claim contradicted by what is clearly visible (wrong player / character / person identity, wrong event actor, wrong scoreline or result, wrong health / status / progress state, wrong skill / item / object, wrong number / label, or an event that did not happen).
  - Commentary fired at a clearly wrong moment (celebratory call during a dead ball, recap before the event happens, reaction to an event the frames do not show within a reasonable window).
  - DELAYED RECAP COVERAGE: remaining silent through visible setup / action / state changes, then describing the completed sequence only after its outcome is already known.
  - ANALYSIS-DOMINANT COVERAGE: sustained tactics, strategy, background, or prediction while salient play unfolds, without saying what the frames show the participants doing and what visibly results. This is a coverage / correspondence failure even when the analysis is plausible.
  - LOW-INFORMATION HEDGING: repeated `might` / `possibly` / `seems` / `could` language that neither forecasts a meaningful event nor explains concrete visible evidence.
  - CUE-FREE INTENT READING: inferring aggression, engagement, pressure, plans, or mental state from generic movement / proximity / facing / looking cues that also fit ordinary traversal or scouting.
  - SAFE GENERIC NARRATION: technically true but non-informative transitions, generic motion, or universally applicable statements that fail to identify the meaningful actor / action / state change / outcome.
  - CONSERVATIVE OUTCOME-ONLY NARRATION: repeatedly ignoring visible setup / intent / commitment cues and speaking only after the result becomes certain. Accurate final outcomes do not recover those missed live opportunities.
  - Generic strategic claims that could fit almost any game state, or confident causal / predictive claims not supported by frames observed so far.
  - (When a Cocaster track is shown) Talking over the partner: opening a turn in a second where the partner's line is still mid-utterance (ends with "..."), instead of waiting for a natural handoff.
  - Stalled repetition or hollow generic filler that does neither description nor analysis.

Do NOT require exhaustive literal narration: concise synthesis across adjacent seconds is natural only when it begins within an unfolding beat's live window (or the natural latency above); it is not permission to reclaim earlier beats after the sequence is complete. Brief silences or grounded analysis during calm stretches are fine. However, high scores require a healthy play-by-play core. A rollout that is predominantly analysis and repeatedly misses decisive visible actions or outcomes must score 4 or below, even if its strategy talk is plausible and fluent. Factual accuracy remains essential: lively delivery cannot rescue basic visual mistakes. Once live coverage and facts are sound, reward sharp timing, initiative, fluency, game understanding, and emotional / analytical value.

When a separate Cocaster track is provided (multi-commentator clips), part of each rollout's score is its turn-taking relative to the partner. Do NOT require the rollout to repeat the partner's words. REWARD picking up / building on / rebutting at natural handoffs (after the partner finishes a thought — its line ends with "."/"!"/"?" — or goes silent). PENALIZE talking over the partner: opening a turn while the partner's line is still mid-utterance ("..."). Staying quiet while the partner carries the moment is correct.

Score anchors:
  10 — Exceptional: reacts causally to essentially every important setup, action, state change, and confirmed outcome as each becomes visible; facts, timing, flow, and grounded insight are all excellent with no meaningful defect.
   9 — Excellent: all decisive beats and nearly all secondary ones are called when they become knowable, including factual live setup / commitment descriptions before confirmed outcomes where visible, with at most one minor omission, roughly one-second delay, or small delivery issue and no meaningful factual error; any anticipation is sparse and passes the strict cue test.
   8 — Strong: most decisive beats and at least a majority of eligible setup / commitment cues are covered accurately before their outcomes, observable-event content clearly forms the majority, and there is no clear factual contradiction, but one meaningful beat is missed, a detail is cautiously imprecise, or a secondary sequence is compressed.
   7 — Good but uneven: the main action and result are factually correct with broadly causal timing, but several supporting beats arrive late / go uncovered or more than half of eligible setup / commitment moments are missed; alternatively, there is one small localized incorrect detail.
   6 — Partial: contains several timely and factually grounded calls, but also multiple delayed / missed beats, analysis-dominant stretches, or one meaningful false concrete detail that weakens trust.
   5 — Weak: some concrete commentary is timely and correct, but much of the rollout is incomplete, analysis-heavy, or mixed with unsupported specifics; delayed summaries receive synthesis credit but no beat-coverage credit.
   4 — Poor: predominantly waits and summarizes completed sequences, predominantly substitutes analysis for play-by-play, offers only a few correct live observations, or makes a central contradiction about the actor, action, state change, or outcome.
   3 — Very poor: mostly generic strategy, prediction, filler, silence, late recap, or repeated false specifics, with at most one trustworthy real-time visual call.
   2 — Nearly unusable: almost entirely silent or visually detached during the unfolding action; any eventual recap is trivial, vague, or too late to function as live commentary.
   1 — Complete failure: entirely silent despite clear live action, broadly hallucinates / contradicts the frames, or is otherwise unusable as online commentary.
\end{lstlisting}
\end{interactionprompt}

\begin{interactionprompt}{MM-TrajQ System Prompt: Guidance Rubric}
\lstinputlisting[style=judgeprompt]{chapters/judge_prompts/part_26.txt}
\end{interactionprompt}

\begin{interactionprompt}{MM-TrajQ System Prompt: Collaborative Presentation Rubric}
\lstinputlisting[style=judgeprompt]{chapters/judge_prompts/part_27.txt}
\end{interactionprompt}

\begin{interactionprompt}{MM-TrajQ System Prompt: Persona Fit}
\lstinputlisting[style=judgeprompt]{chapters/judge_prompts/part_28.txt}
\end{interactionprompt}

\begin{interactionprompt}{MM-TrajQ System Prompt: Hallucinated State Tracking (Guidance)}
\lstinputlisting[style=judgeprompt]{chapters/judge_prompts/part_29.txt}
\end{interactionprompt}

\begin{interactionprompt}{MM-TrajQ System Prompt: Scoring Model}
\lstinputlisting[style=judgeprompt]{chapters/judge_prompts/part_30.txt}
\end{interactionprompt}

\end{document}